\PassOptionsToPackage{dvipsnames,table}{xcolor}
\documentclass{pinepaper}

\usepackage{tabularx}
\usepackage{marvosym}
\usepackage{afterpage}

\usepackage{adjustbox}
\usepackage{pifont} %
\newcommand{\cmark}{\ding{51}}
\newcommand{\xmark}{\ding{55}}

\newtheorem{lemma}{Lemma}
\newtheorem{proposition}{Proposition}
\newtheorem{corollary}{Corollary}
\newtheorem{remark}{Remark}

\usepackage{placeins}

\definecolor{flowbg}{RGB}{255,252,226}

\title{Flow-GRO: A Conditioned-Source Action Head for Flow-Matching Vision-Language-Action Models}

\author{%
Bofang~Jia\textsuperscript{1},
Kai~Tang\textsuperscript{1},
Yingqi~Zheng\textsuperscript{1},
Wei~Xiao\textsuperscript{2},
Haichao~Liu\textsuperscript{1},
Zhenyu~Wu\textsuperscript{3},
Xinyang~Song\textsuperscript{1},
Yuquan~Xue\textsuperscript{1},
Ziwei~Wang\textsuperscript{1\Letter}%
}

\date{%
  {\normalsize \mbox{\textsuperscript{1}Nanyang Technological University}, \mbox{\textsuperscript{2}Fudan University}, \mbox{\textsuperscript{3}Beijing University of Posts and Telecommunications}}\\[0.15em]
  {\small \textsuperscript{\Letter}Corresponding author}}

\pinecrests{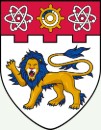,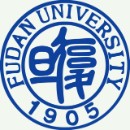,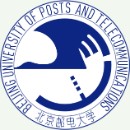}
\correspondence{\href{mailto:jiabofang@outlook.com}{jiabofang@outlook.com}, \href{mailto:ziwei.wang@ntu.edu.sg}{ziwei.wang@ntu.edu.sg}}
\codepage{https://github.com/BofangJia/Flow-GRO}
\projectpage{https://bofangjia.github.io/Flow-GRO/}

\begin{document}
\makepinetitle

\begin{pineabstract}

Flow-based Vision-Language-Action (VLA) policies generate robot actions through a source-to-action process under multimodal conditioning, with the source distribution determining the initial states of generation. 
Although conditioned-source methods replace a fixed Gaussian with a context-dependent distribution, standard imitation supervises each source-to-action path independently and does not explicitly compare candidate starts under the same generation process.
We therefore introduce Flow-GRO, a conditioned-source action head that separates source prediction from action conditioning and compares candidate starts through their terminal actions.
Linear path-state matching jointly trains the conditional source distribution and the source-to-action process, while Group-Relative Optimization (GRO) forms paired candidates around the predicted source mean and converts their relative terminal-action errors into group-relative weights for a source-mean update.
Action Positional Embedding (APOS) and Action Self-Attention (ASA) support action modeling, while Attention Memory provides recent history only through the action condition.
Candidate groups are used only during training, whereas inference follows a single deterministic source-to-action path.
We evaluate our model on both simulation benchmarks and real-world scenarios, where it shows significant promise in long-horizon manipulation, training efficiency, and multi-task deployment on real robots.

\end{pineabstract}

\section{Introduction}

Recent Vision-Language-Action (VLA) models \cite{kim2024openvla,black2024pi0,kim2025fine,physicalintelligence2025pi05,wang2026vla,cui2025openhelix} build robot policies by connecting pretrained vision-language representations with action prediction modules. Much of this progress has come from stronger vision-language backbones, larger embodied datasets, multimodal pretraining, and more effective feature routing. These advances improve the information available to the policy, but do not by themselves determine how flow-based action generation should be initialized and organized. In flow-based VLA policies\cite{black2024pi0,physicalintelligence2025pi05,zhong2026noise}, action generation can be viewed as a source-to-action process that transforms initial action-space states into actions under multimodal conditioning. The source distribution determines the possible starting states of this process, making source initialization a distinct design problem at the interface between multimodal representation and action generation.

Many flow-based action heads begin from a fixed Gaussian source,
while conditioned-source methods predict a context-dependent source
distribution. Yet candidate starts around the predicted mean can
produce different terminal-action errors under the same generation
process. Per-path imitation supervises each source-to-action path,
including the predicted-mean path, but does not explicitly compare
candidate starts within the same training example. We thus ask:
\textbf{How can a flow-based action head learn not only where
generation should start, but which candidate start leads to a better terminal action?}

\begin{figure}[!t]
    \centering
    \includegraphics[width=0.62\linewidth]{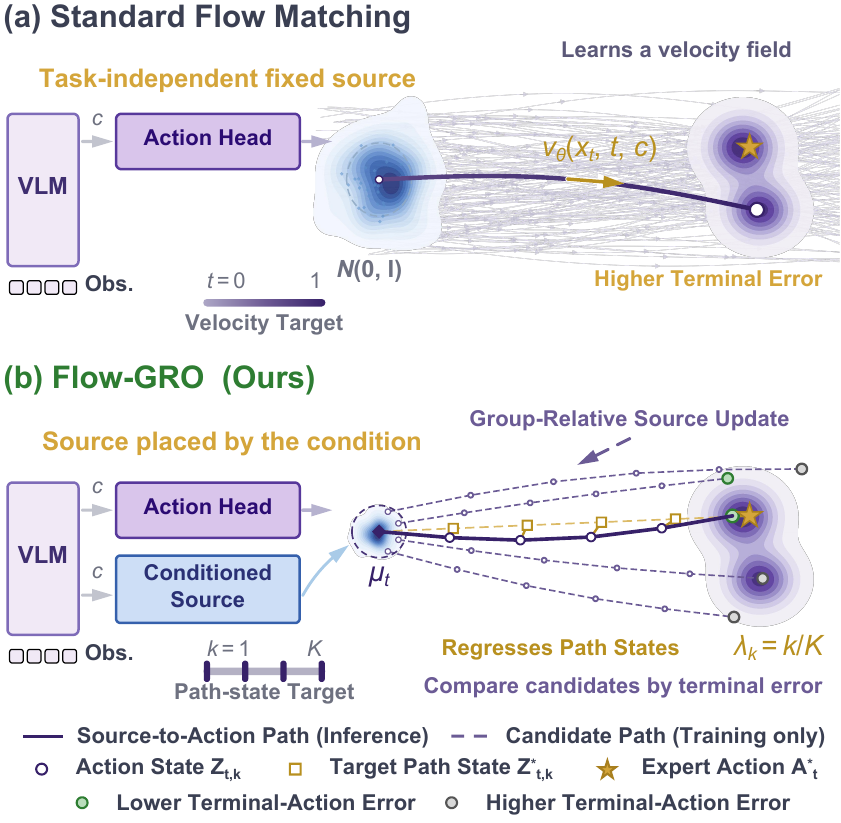}
    \caption{\textbf{Comparison between standard flow matching and Flow-GRO.} Flow-GRO learns a conditioned source and compares candidate starts through their terminal actions.}
    \label{fig:teaser}
\end{figure}

To answer this question, we introduce Flow-GRO. Its main idea is to judge each candidate start by the terminal action it produces. 
Flow-GRO assigns multimodal representations two distinct roles. The source branch predicts a context-dependent source distribution from multi-layer VLM features and robot state, while the action-conditioning branch provides multimodal condition tokens throughout source-to-action generation. 
In our finite-step realization, linear path-state matching trains the sampled source paths and the path initialized at the predicted mean by matching their intermediate action states to the corresponding linear paths from each source start to the expert action.
During training, Group-Relative Optimization (GRO) forms paired
candidates around the predicted source mean, applies the same
source-to-action process to each candidate, and compares the resulting terminal actions with the expert action.
The resulting group-relative weights define a source-mean update based on within-group terminal-action errors.

Beyond source comparison, we further strengthen action modeling by distinguishing future execution positions and modeling dependencies among future actions. APOS encodes future execution positions, while ASA models dependencies among future actions. Attention Memory further conditions action generation on recent execution history through the action condition, without directly conditioning source prediction on action history.

We determine the final design through a progressive study of source comparison, action modeling, and history conditioning. We then evaluate the resulting policy in simulation and on real robots, including long-horizon and multi-task settings, and report transfer performance and analyze training efficiency. Our contributions are summarized below.

\begin{itemize}

    \item We introduce Flow-GRO, a conditioned-source action head that compares paired candidate starts through their terminal actions and updates the predicted source mean with group-relative weights.

    \item We formulate linear path-state matching to train the same
    finite-step source-to-action process used for candidate comparison and deterministic inference.

    \item We develop APOS and ASA for action modeling, with
    Attention Memory providing recent execution history only through the action condition.

\end{itemize}

\section{Related Work}

\subsection{Source Initialization in Generative Policies}

Many generative robot policies condition action generation on multimodal inputs but still begin from a fixed Gaussian source. Recent work instead treats source initialization itself as a policy design choice. BRIDGER\cite{chen2024don} allows fixed noise to be replaced with a behavior-informed source, Cocos\cite{dong2026conditioning} predicts a context-dependent source mean, and LeaP\cite{dai2026should} further learns both the mean and variance of an action-space source distribution. 

Beyond adapting the location and scale of the source distribution,
robot policies have introduced temporal structure into
initialization. ResVLA\cite{zhong2026noise} anchors generation on
predicted low-frequency action intent, whereas WarmPrior\cite{kang2026warmprior} constructs the source from recent
actions or previous forecasts. These source designs determine where source-to-action generation begins, but do not explicitly compare candidate starts using the terminal actions they generate.

\subsection{Source Optimization through Generated Actions}

Once source initialization is treated as a policy design choice, a
natural next question is how generated actions should be used to
compare possible starts. DSRL\cite{wagenmaker2025steering}
treats the initial latent source as an observation-conditioned policy variable, LP-DS\cite{simsir2026lagrangian} learns a constrained state-dependent perturbation of Gaussian noise, and
GoldenStart\cite{zhang2026goldenstart} uses Q-guided source priors to favor high-value starts. These methods show that source initialization can be optimized using task-level or value-based feedback. They leave open how candidate starts should be compared when the available reference is an expert demonstration.

Flow-GRO addresses this demonstration-relative setting. It forms
paired candidates around the predicted source mean, completes them
through the same source-to-action map, and compares their terminal
actions with the expert action. Their normalized terminal-action
errors define group-relative weights for an update of the predicted
source mean.

\subsection{Flow-Based Source-to-Action Learning}

Canonical flow matching learns a time-dependent vector field along a prescribed probability path, and VLA models integrate this field to generate actions. Consistency-based policies\cite{zhang2025flowpolicy} and flow-map methods\cite{boffi2024flow} reduce repeated integration through self-consistent or direct mappings. Flow-GRO uses linear path-state matching to supervise the action states produced by recursive source-to-action updates. The generated states are matched to a linear target path from each source start to the demonstrated action, training the same finite-step map that is later used to complete and compare source candidates.

Path-state supervision specifies state evolution but leaves action
modeling and history conditioning unresolved. Streaming Flow Policy\cite{jiang2025streaming} places temporal structure in action trajectories, while VLA-Adapter\cite{wang2026vla} models interactions among action latents. AR-VLA\cite{hu2026ar} and MemoryVLA\cite{shi2025memoryvla} preserve cross-step context through action-side memory and a perceptual-cognitive memory interface. These works address action interactions and cross-step context through separate mechanisms. We therefore study action modeling and history conditioning within a source-to-action process.

\section{Flow-GRO Methodology}
\label{sec:method}

We first define the source-to-action policy and its path-state
objective. We then study source comparison, action modeling, and
history conditioning through a progressive design analysis. The
resulting findings inform the final Flow-GRO policy, which we
formalize in the last subsection.

\subsection{Source-to-Action Policy}

We define the source-to-action policy shared by all design variants, in which multimodal representations determine where generation begins and how it proceeds.

\noindent\textbf{Demonstrations and Role-Specific Conditions.}
We train on demonstrations
$\mathcal D=\{(\xi_t,A_t^\star)\}_{t=1}^{N_{\mathcal D}}$, where
$\xi_t=(o_t,l_t,s_t)$ contains the observation, language instruction, and robot state, and
$A_t^\star=[a_t^\star,\ldots,a_{t+H-1}^\star]
\in\mathbb R^{H\times d_a}$
is an expert action with horizon $H$ and action dimension $d_a$.

A vision-language backbone extracts
$\mathcal V_t=\{V_t^{(\ell)}\}_{\ell\in\mathcal L}
=f_\psi(o_t,l_t)$, after which two role-specific branches produce
\begin{equation}
\begin{aligned}
c_t^{\mathrm{src}}
&=h_{\omega_{\mathrm{src}}}^{\mathrm{src}}(\mathcal V_t,s_t)
\in\mathbb R^{d_h},\\
\bar C_t^{\mathrm{act}}
&=h_{\omega_{\mathrm{act}}}^{\mathrm{act}}(\mathcal V_t,s_t)
\in\mathbb R^{N_c\times d_h}.
\end{aligned}
\label{eq:method:role-conditions}
\end{equation}
Here $\mathcal L$, $d_h$, and $N_c$ denote the selected backbone layers,
hidden width, and number of action-conditioning tokens. 
The source condition determines where generation begins, while the
action-conditioning tokens guide how the selected source is
transformed. We denote the effective action condition by
$\widetilde C_t^{\mathrm{act}}$. When history is not added directly
to this condition,
$\widetilde C_t^{\mathrm{act}}=\bar C_t^{\mathrm{act}}$.

\noindent\textbf{Conditional Source Distribution.}
The source branch maps $c_t^{\mathrm{src}}$ to a factorized Gaussian over
$Z_{t,0}\in\mathbb R^{H\times d_a}$,
\begin{equation}
\begin{gathered}
\mu_t=\mu_\phi(c_t^{\mathrm{src}}),\qquad
\sigma_t=\sigma_\phi(c_t^{\mathrm{src}}),\\[-2pt]
q_\phi\!\left(Z_{t,0}\mid c_t^{\mathrm{src}}\right)
=\mathcal N\!\left(\mu_t,\operatorname{diag}(\sigma_t^2)\right).
\end{gathered}
\label{eq:method:conditional-source}
\end{equation}
Here
$\mu_t,\sigma_t\in\mathbb R^{H\times d_a}$,
$\sigma_t>0$, and the Gaussian factorizes over the $H d_a$ action
coordinates. At inference, generation starts  deterministically from $\mu_t$, while $\sigma_t$
controls the dispersion of training-time source samples.

\noindent\textbf{Source-to-Action Process.}
Given $Z_{t,0}$ and $\widetilde C_t^{\mathrm{act}}$, the policy applies
$K\geq2$ updates indexed by $k=0,\ldots,K-1$. We use
$\eta_k=1/K$ in the design study and let
$\tau_k=k/(K-1)$ denote normalized generation progress. Each update is
\begin{equation}
\begin{aligned}
\Delta Z_{t,k}
&=v_\theta\!\left(
Z_{t,k},k,\tau_k,\widetilde C_t^{\mathrm{act}}
\right),\\[-2pt]
Z_{t,k+1}
&=Z_{t,k}+\eta_k\Delta Z_{t,k}.
\end{aligned}
\label{eq:method:source-to-action-update}
\end{equation}
Here $v_\theta$ predicts the step-conditioned update. Both $k$ and $\tau_k$ encode the same update stage at different architectural sites. A single update-step embedding $E_k(k)$ is shared across the action blocks and modulates each block's cross-attention input, whereas the progress encoding $E_\tau(\tau_k)$ is fused into each action representation and shared across the $H$ future positions. 
Thus, $E_\tau(\tau_k)$ identifies progress along source-to-action
generation, but does not distinguish the execution positions of the
$H$ future actions.

For fixed
$(Z_{t,0},\widetilde C_t^{\mathrm{act}})$, composing the updates yields
\begin{equation}
\widehat A_t=Z_{t,K}
=F_\theta^{(K)}\!\left(
Z_{t,0},\widetilde C_t^{\mathrm{act}}
\right),
\label{eq:method:generated-action}
\end{equation}
where $F_\theta^{(K)}$ denotes the resulting $K$-step map.

\noindent\textbf{Linear Path-State Matching.}
To train this map, linear path-state matching supervises the action state produced after each update. For $j=1,\ldots,J$, let
$\epsilon_j\in\mathbb R^{H\times d_a}$ have i.i.d.\
$\mathcal N(0,1)$ entries and define
$Z_{t,0}^{\,j}=\mu_t+\sigma_t\odot\epsilon_j$.
We also use the predicted-mean start
$Z_{t,0}^{\mu}=\mu_t$.

For $r\in\{1,\ldots,J\}\cup\{\mu\}$, let $Z_{t,k}^{\,r}$ denote the action state obtained after $k$ recursive updates from $Z_{t,0}^{\,r}$.
We supervise this generated state against the linear target path
\begin{equation}
\begin{gathered}
\lambda_k=\frac{k}{K},\qquad k=0,\ldots,K,\\[-2pt]
Z_{t,k}^{\star,r}
=(1-\lambda_k)Z_{t,0}^{\,r}+\lambda_k A_t^\star.
\end{gathered}
\label{eq:method:linear-reference-path}
\end{equation}
Here $\lambda_k$ locates the $K+1$ equally spaced target states from
$Z_{t,0}^{\,r}$ to $A_t^\star$, consistent with the uniform update
schedule, while $\tau_k$ conditions the transition from $Z_{t,k}$ to
$Z_{t,k+1}$. We differentiate through all $K$ recursive updates and through $Z_{t,0}^{\,r}$ in the linear target path.

Using the scalar Smooth L1 loss $\rho$ with transition threshold $\beta=1$, averaged uniformly over the $H d_a$ action coordinates, we minimize
\begin{equation}
\begin{aligned}
\mathcal L_{\mathrm{path}}={}&
\frac{1}{JK}\sum_{j=1}^{J}\sum_{k=1}^{K}
\rho\!\left(Z_{t,k}^{\,j},Z_{t,k}^{\star,j}\right)\\[-2pt]
&+\frac{\lambda_\mu}{K}\sum_{k=1}^{K}
\rho\!\left(Z_{t,k}^{\mu},Z_{t,k}^{\star,\mu}\right).
\end{aligned}
\label{eq:method:path-state-loss}
\end{equation}
We use $\lambda_\mu=1$. The first term supervises sampled source
paths, while the second supervises the predicted-mean path used at
deterministic inference. Because the second sum includes $k=K$, its
terminal-action error is backpropagated through $\mu_t$. 
Thus, $\mathcal L_{\mathrm{path}}$ jointly trains the conditional
source distribution and the $K$-step generation map, while GRO
adds an explicit group-relative comparison among candidate starts.

\begin{figure}[!t]
    \centering
    \includegraphics[width=0.62\linewidth]{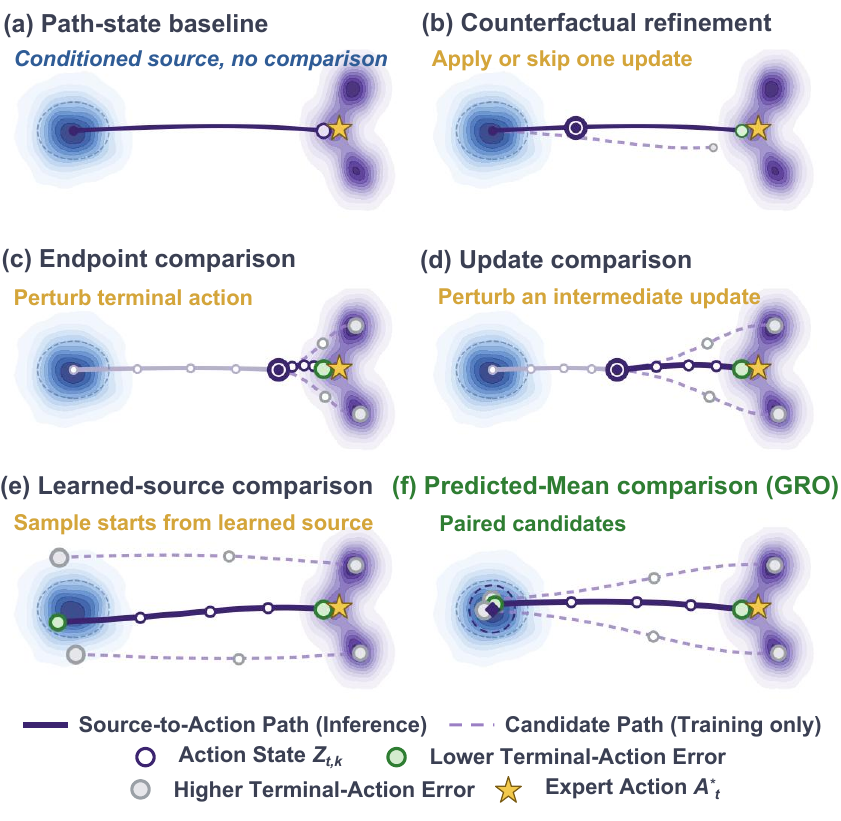}
    \caption{\textbf{Source-to-action comparison formulations studied in
    Question~1.1.}}
    \label{fig:q1_1_formulations}
\end{figure}

\subsection{What Makes Source-to-Action Learning Effective?}
\label{sec:design_study}

Although source-to-action learning allows different choices for source comparison, action modeling, and history conditioning, it remains unclear which choices are most effective. We therefore focus on the following questions.

\noindent\textbf{Question 1.1.}
What should be compared, and when should quality be evaluated, during source-to-action generation?

\noindent\textbf{Question 1.2.}
How should future actions be represented and coordinated during source-to-action generation?

\noindent\textbf{Question 1.3.}
How should recent action history condition the source-to-action policy?

\begin{figure}[!t]
    \centering
    \includegraphics[width=0.62\linewidth]{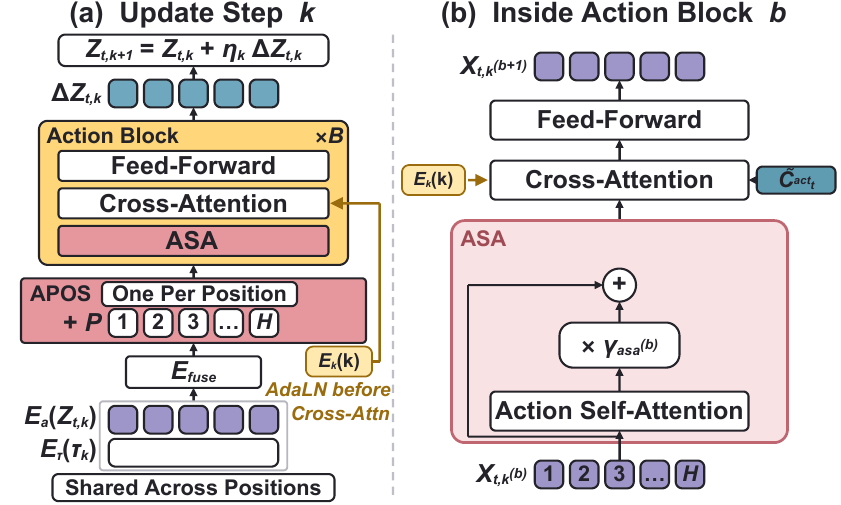}
    \caption{\textbf{Action modeling selected in Question~1.2.}}
    \label{fig:q1_2_formulations}
\end{figure}

\begin{figure}[t]
    \centering
    \includegraphics[width=0.62\linewidth]{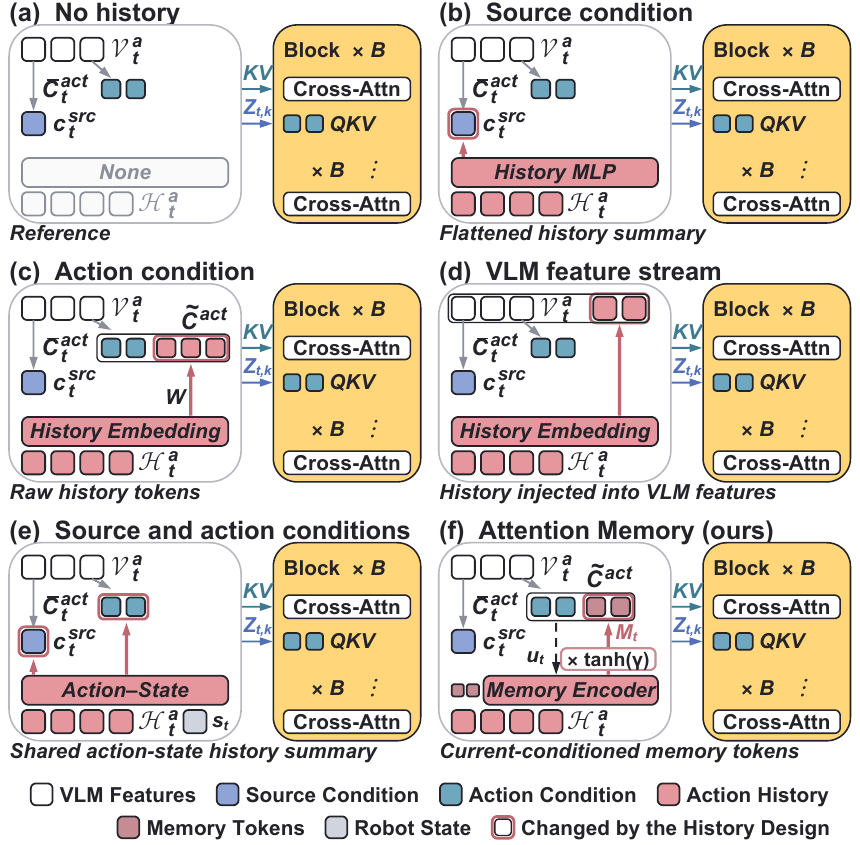}
    \caption{\textbf{History-conditioning designs studied in Question~1.3.}}
    \label{fig:q3_history_routing}
\end{figure}

\noindent\textbf{Progressive Design Protocol.}
Our progressive study starts from a basic DiT-based action head and incrementally introduces the components of Flow-GRO to assess their contributions.
The study proceeds in three stages on LIBERO-Long, with the selected design from each stage used in the next. For Question~1.1, we compare counterfactual refinement, endpoint comparison, update comparison, learned-source comparison, and predicted-mean candidate comparison, as illustrated in Fig.~\ref{fig:q1_1_formulations}. These designs compare the effect of a selected update, perturb the endpoint or an intermediate update, or compare terminal actions generated from starts sampled from the learned source distribution or placed around its predicted mean. For Question~1.2, we compare the base policy, APOS, ASA, and their combination, as summarized in
Fig.~\ref{fig:q1_2_formulations}. For Question~1.3, we compare a no-history reference with five designs that vary both history placement and representation, as summarized in
Fig.~\ref{fig:q3_history_routing}. The tested designs use source-side history, raw history tokens in the action condition, direct VLM-stream injection, a state-action summary shared across the source and action pathways, or current-conditioned Attention Memory. The results of the progressive study are summarized in Fig.~\ref{fig:design_results}.

\noindent\textbf{Key Finding 1.}
\textbf{Candidate comparison around the predicted source mean performs best.}
The selected formulation forms paired candidates around the predicted source mean, completes each through the same source-to-action process, and compares their terminal-action errors. Among the evaluated designs, evaluating candidates through their terminal actions achieves the highest success rate. We retain this formulation as GRO and next study action modeling.

\medskip
\noindent\textbf{Key Finding 2.}
\textbf{APOS and ASA perform best when combined.}
The structure is illustrated in Fig.~\ref{fig:q1_2_formulations}. The result supports jointly modeling execution-position identity and dependencies among future actions. APOS provides execution-position identity, while ASA models dependencies among future actions. We retain both for the subsequent history-conditioning study.

\medskip
\noindent\textbf{Key Finding 3.}
\textbf{Current-conditioned Attention Memory performs best among the tested history-conditioning designs.}
Among the evaluated designs, compressing valid history into
current-conditioned memory tokens and appending them to the action
condition achieves the highest success rate. We retain this design
while leaving the source condition and VLM feature stream unchanged.

\noindent\textbf{Policy Determination.}
The selected source comparison, action-modeling, and
history-conditioning together define the final Flow-GRO policy, which we formalize next.

\subsection{Flow-GRO}
\label{sec:flowgro}

\noindent\textbf{Group-Relative Optimization.}
Linear path-state matching supervises the $J$ sampled source paths and the predicted-mean path, but it does not explicitly compare candidate starts within the same training example. GRO therefore constructs a separate group of $G$ paired candidates around the predicted source mean. 
These candidates receive no path-state targets and are used only
to train the predicted source mean that initializes deterministic
inference.

For each training example, let $\bar\mu_t=\operatorname{sg}(\mu_t)$
be a stop-gradient copy of the predicted source mean, and let $D=H d_a$. 
We construct
\begin{equation}
\begin{aligned}
\alpha_t
&=\max\left\{
\kappa\frac{\|A_t^\star-\bar\mu_t\|_F}{\sqrt{D}},
\epsilon_\alpha
\right\},\\[-2pt]
\widetilde Z_{t,0}^{\,i}
&=\bar\mu_t+\alpha_t\zeta_i,\qquad i=1,\ldots,G.
\end{aligned}
\label{eq:method:gro-candidates}
\end{equation}
For even $G$, we independently sample $G/2$ tensors with i.i.d.\
standard Gaussian entries and normalize each to satisfy
$D^{-1}\|\zeta_i\|_F^2=1$. We construct the remaining directions as
$\zeta_{i+G/2}=-\zeta_i$ for $i=1,\ldots,G/2$.
These directions define paired perturbations around the predicted
mean with equal per-coordinate RMS displacement $\alpha_t$. Since
$\|\zeta_i\|_F=\sqrt D$, each candidate has Euclidean displacement
$\alpha_t\sqrt D$ from the group center. The normalized
mean-to-expert discrepancy sets the perturbation scale, with
$\kappa$ controlling its magnitude and $\epsilon_\alpha$
lower-bounding it. The learned scale $\sigma_t$ continues to control source sampling for $\mathcal L_{\mathrm{path}}$.

For each candidate, we compute its terminal-action error after the
complete $K$-step source-to-action process:
\begin{equation}
e_t^i
=\rho\!\left(
F_\theta^{(K)}\!\left(
\widetilde Z_{t,0}^{\,i},\widetilde C_t^{\mathrm{act}}
\right),A_t^\star
\right).
\label{eq:method:gro-terminal-error}
\end{equation}
Since all candidates share the same effective action condition, source-to-action map, expert target, and loss, only the source start varies within the group. Differences in $e_t^i$ therefore measure the terminal-error response to source-start variation within the current training example.
\afterpage{%
\begin{figure*}[t]
    \centering
    \includegraphics[width=\linewidth]{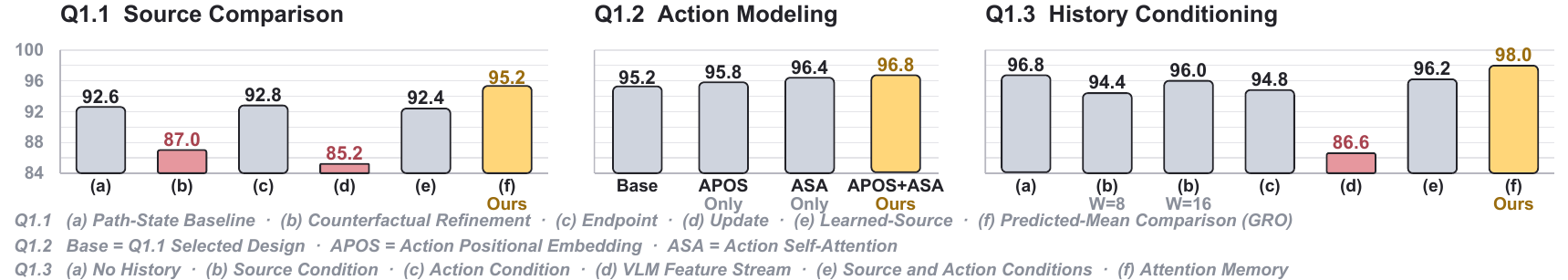}
    \caption{\textbf{Success rates (\%) in the progressive design study on LIBERO-Long.}}
    \label{fig:design_results}
\end{figure*}}

We convert the terminal-action errors into group-relative weights,
\begin{gather}
\bar e_t=\frac{1}{G}\sum_{i=1}^{G}e_t^i,
\quad
s_{e,t}=
\left[
\frac{1}{G}\sum_{i=1}^{G}(e_t^i-\bar e_t)^2
\right]^{1/2},
\label{eq:method:gro-statistics}\\[3pt]
w_t^i
=\mathbf 1\!\left[s_{e,t}\geq\delta_e\right]
\frac{\bar e_t-e_t^i}{s_{e,t}+\epsilon_w}.
\label{eq:method:gro-weights}
\end{gather}
The threshold $\delta_e$ deactivates groups with insufficient
terminal-action error variation, while $\epsilon_w$ stabilizes
normalization. For each active group, lower-error candidates receive positive weights, higher-error candidates receive negative weights, and $\sum_i w_t^i=0$. Equivalently, if $r_t^i=-e_t^i$ denotes the score of candidate $i$,
then $w_t^i$ is its standardized score within the candidate group.

We use these weights to implement the source-mean update with a
stop-gradient surrogate objective:
\begin{equation}
\mathcal L_{\mathrm{GRO}}
=\frac{1}{2GD\alpha_t^2}\sum_{i=1}^{G}w_t^i
\left\|\widetilde Z_{t,0}^{\,i}-\mu_t\right\|_F^2.
\label{eq:method:gro-surrogate}
\end{equation}
We stop gradients through the candidate starts, perturbation scale, and relative weights computed from the terminal-action errors. Because the candidates are equidistant from $\bar\mu_t$ and
$\sum_i w_t^i=0$, the surrogate evaluates to zero at
$\mu_t=\bar\mu_t$, while its negative gradient is
\begin{equation}
\left.-\nabla_{\mu_t}\mathcal L_{\mathrm{GRO}}
\right|_{\mu_t=\bar\mu_t}
=\frac{1}{GD\alpha_t}\sum_{i=1}^{G}w_t^i\zeta_i.
\label{eq:method:gro-source-direction}
\end{equation}
Lower-error candidates attract the predicted mean, whereas higher-error candidates repel it. This implements group-relative comparison directly in source space. Under the paired construction, the update is a group-normalized antithetic finite-difference direction of the terminal imitation objective. Unlike the terminal-gradient term at the predicted mean in Eq.~\eqref{eq:method:path-state-loss}, it probes the finite radius set by Eq.~\eqref{eq:method:gro-candidates}, does not differentiate through candidate completion, and is normalized by the group error scale.

\noindent\textbf{Action Modeling.}
We further improve action modeling by distinguishing future execution positions and modeling dependencies among future actions. We first add a learned Action Positional Embedding (APOS) after action-progress fusion,
\begin{equation}
X_{t,k}^{(0)}
=E_{\mathrm{fuse}}\!\left(
[E_a(Z_{t,k});E_\tau(\tau_k)]
\right)+P.
\label{eq:method:apos}
\end{equation}
Here $P\in\mathbb R^{H\times d_h}$ is shared across all $K$ source-to-action updates, and its $h$-th row identifies the execution position of the $h$-th future action.

Given these position-aware representations, each action block $b=0,\ldots,B-1$ applies Action Self-Attention (ASA) across the $H$ representations before multimodal cross-attention,
\begin{equation}
\bar X_{t,k}^{(b)}
=X_{t,k}^{(b)}
+\gamma_{\mathrm{asa}}^{(b)}
\operatorname{SA}^{(b)}\!\left(
\operatorname{LN}(X_{t,k}^{(b)})
\right).
\label{eq:method:asa}
\end{equation}
Here $\operatorname{SA}^{(b)}$ is the block's self-attention module, and $\gamma_{\mathrm{asa}}^{(b)}$ is its learned scalar gate. The resulting state is modulated by $E_k(k)$ through AdaLN before multimodal cross-attention, followed by the feed-forward layer to produce $X_{t,k}^{(b+1)}$.

We initialize $P$ and all ASA gates to zero, so their contributions vanish at initialization. Recent execution history is incorporated separately through the action condition.

\noindent\textbf{Attention Memory.}
Attention Memory forms $M$ current-conditioned memory tokens from a masked $W$-step action history. Let
\begin{equation}
\begin{gathered}
\mathcal H_t^a=[a_{t-W},\ldots,a_{t-1}]
\in\mathbb R^{W\times d_a},\
\nu_t^a\in\{0,1\}^{W},
\end{gathered}
\label{eq:method:action-history}
\end{equation}
denote the recent action history and its validity mask. We encode the history as
\begin{equation}
E_t^{\mathrm{hist}}
=E_h\!\left(\mathcal H_t^a,\nu_t^a\right)
\in\mathbb R^{W\times d_h},
\label{eq:method:history-encoding}
\end{equation}
where $E_h$ concatenates each action with its validity indicator, projects the result, and adds learned history-position embeddings and a shared token-type embedding for history.

We summarize the base action condition as
\begin{equation}
u_t
=g_c\!\left(\operatorname{MeanPool}\!\left(
\bar C_t^{\mathrm{act}}\right)\right)
\in\mathbb R^{1\times d_h},
\label{eq:method:condition-summary}
\end{equation}
where $g_c$ is a learned condition-summary projection. Using learned memory queries $Q_{\mathrm{mem}}\in\mathbb R^{M\times d_h}$, we form
\begin{equation}
S_t=\left[Q_{\mathrm{mem}};u_t;E_t^{\mathrm{hist}}\right]
\in\mathbb R^{(M+1+W)\times d_h},
\label{eq:method:memory-input}
\end{equation}
with validity mask
\begin{equation}
m_t^{\mathrm{mem}}
=\left[\mathbf 1_M;1;\nu_t^a\right]
\in\{0,1\}^{M+1+W}.
\label{eq:method:memory-mask}
\end{equation}
The memory queries and the condition-summary token $u_t$ are always valid, while $\nu_t^a$ masks unavailable history positions. We retain only the query outputs of the Transformer memory encoder
$\operatorname{MemEnc}$,
\begin{equation}
M_t=\left[
\operatorname{MemEnc}\!\left(S_t,m_t^{\mathrm{mem}}\right)
\right]_{1:M}
\in\mathbb R^{M\times d_h}.
\label{eq:method:memory-output}
\end{equation}
These outputs provide a fixed-size summary of valid history conditioned on the base action condition.

We append the gated memory tokens to the base action condition,
\begin{equation}
\widetilde C_t^{\mathrm{act}}
=\left[\bar C_t^{\mathrm{act}};
\tanh(\gamma_{\mathrm{mem}})M_t\right]
\in\mathbb R^{(N_c+M)\times d_h}.
\label{eq:method:effective-action-condition}
\end{equation}
The scalar gate $\gamma_{\mathrm{mem}}$ is initialized to zero, so $\tanh(\gamma_{\mathrm{mem}})M_t=0$ at initialization. The same effective condition is reused throughout the $K$ source-to-action updates. Only the action condition is augmented, while the source condition $c_t^{\mathrm{src}}$ and VLM features $\mathcal V_t$ remain unchanged.

\noindent\textbf{Training and Inference.}
Flow-GRO is trained with
\begin{equation}
\mathcal L_{\mathrm{train}}
=\mathcal L_{\mathrm{path}}
+\lambda_{\mathrm{GRO}}\mathcal L_{\mathrm{GRO}},
\label{eq:method:training-objective}
\end{equation}
where $\lambda_{\mathrm{GRO}}$ scales the GRO source-mean update. The conditional source distribution and the complete $K$-step source-to-action process receive path-state supervision through $\mathcal L_{\mathrm{path}}$. APOS, ASA, and Attention Memory require no separate temporal or memory objective.

At inference, the same effective action condition is constructed from the base action condition and available action history. Generation then follows a single deterministic $K$-step path from $\mu_t$,
\begin{equation}
\widehat A_t
=F_\theta^{(K)}\!\left(
\mu_t,\widetilde C_t^{\mathrm{act}}
\right).
\label{eq:method:deterministic-inference}
\end{equation}
APOS, ASA, and Attention Memory remain active during inference,
whereas sampled source paths and the GRO candidate group are used only during training.

\section{Experiments}

We conduct experiments to answer the following questions.

\noindent\textbf{Question 2.1.}
How do source conditioning, supervision, and GRO interact on LIBERO-Long?

\noindent\textbf{Question 2.2.}
Does Flow-GRO remain effective when transferred to a different flow-matching VLA?

\noindent\textbf{Question 2.3.}
How does Flow-GRO compare with existing methods on simulation and real-world tasks?

\noindent\textbf{Question 2.4.}
How do the selected components and alternative source-update signals affect the complete policy?

\noindent\textbf{Experiment Overview.}
We first compare different formulations on LIBERO-Long under the same setting, then transfer Flow-GRO to $\pi_{0.5}$ and report transfer performance and training compute. We next compare the complete policy with existing methods in simulation and on real robots. Finally, we remove the designs selected by the progressive study, compare GRO with an end-to-end terminal-reweighting control, and vary $\lambda_{\mathrm{GRO}}$ on LIBERO-Long.

\begin{table}[t]
\centering
\caption{\textbf{Comparison of different formulations on LIBERO-Long.}}
\label{tab:flow_matching_comparison}
\small
\setlength{\tabcolsep}{4.0pt}
\renewcommand{\arraystretch}{1.05}

\begin{adjustbox}{max width=\columnwidth}
\begin{tabular}{@{}lcccc@{}}
\toprule
\textbf{Method}
& \textbf{Source}
& \textbf{Supervision}
& \textbf{GRO}
& \textbf{Success (\%)} \\
\midrule

Standard Flow Matching
& Fixed Gaussian
& Velocity
& \xmark
& 94.6 \\
\midrule

Flow Matching (FM)
& Conditioned
& Velocity
& \xmark
& 95.0 \\

FM + GRO
& Conditioned
& Velocity
& \cmark
& 86.0 \\

FM + APOS--ASA + Attention Memory
& Conditioned
& Velocity
& \xmark
& 96.6 \\
\midrule

Path-State
& Conditioned
& Path-State
& \xmark
& 92.6 \\

\textbf{Path-State + GRO}
& \textbf{Conditioned}
& \textbf{Path-State}
& \cmark
& \textbf{95.2} \\

\rowcolor{flowbg}
\textbf{Flow-GRO}
& \textbf{Conditioned}
& \textbf{Path-State}
& \cmark
& \textbf{98.0} \\

\bottomrule
\end{tabular}
\end{adjustbox}
\end{table}

\subsection{Formulation and Transfer Studies}

\noindent\textbf{Comparison of Training Formulations.}
We compare different configurations on LIBERO-Long under the same setting. 
Standard Flow Matching uses velocity supervision with a fixed Gaussian source. For the conditioned-source configurations, we evaluate velocity and linear path-state supervision, each with and without GRO.

Table~\ref{tab:flow_matching_comparison} reports 94.6\% success for fixed-source flow matching and 95.0\% for its conditioned-source variant. Under velocity supervision, adding GRO reduces success from 95.0\% to 86.0\%, whereas under path-state supervision it improves success from 92.6\% to 95.2\%. 
APOS--ASA with Attention Memory raises the velocity baseline to 96.6\%, while the complete Flow-GRO policy reaches 98.0\%.
These results support combining predicted-mean candidate comparison
with path-state supervision in Flow-GRO.

\noindent\textbf{Transfer and Optimization Efficiency.}
We apply Flow-GRO to $\pi_{0.5}$ to evaluate whether its benefits extend to another flow-matching VLA. Flow-GRO is trained jointly on the four LIBERO suites for 96 GPU-hours, whereas the $\pi_{0.5}$ SFT result requires more than 96 GPU-hours. As shown in Table~\ref{tab:efficiency_comparison}, Flow-GRO improves the average success rate from 96.9\% to 98.4\% with less training compute, supporting its transferability and training efficiency.

\begin{table}[t]
\centering
\caption{Transfer and training-efficiency comparison of Flow-GRO.}
\label{tab:efficiency_comparison}
\small
\setlength{\tabcolsep}{3.5pt}
\renewcommand{\arraystretch}{1.05}

\begin{adjustbox}{max width=\columnwidth}
\begin{tabular}{@{}lccc@{}}
\toprule
\textbf{Method}
& \textbf{Update Signal}
& \textbf{Four Suites GPU h}
& \textbf{Reported SR (\%)} \\
\midrule

\multicolumn{4}{c}{
\textit{SFT references (Joint training of $\pi_{0.5}$ using four suites.)}
} \\
\midrule

$\pi_{0.5}$ SFT
& Demo. targets
& $>96$
& 96.9 \\

\rowcolor{flowbg}
\textbf{$\pi_{0.5}$ + Flow-GRO}
& \textbf{Demo. targets + comparison}
& \textbf{96}
& \textbf{98.4} \\

\midrule
\addlinespace[2pt]

\multicolumn{4}{c}{
\textit{RL Optimization references (Suite-specific training of $\pi_{0.5}$ using four suites.)}
} \\
\midrule

$\pi_{\mathrm{RL}}$-Flow-SDE~\cite{chen2025pirl}
& Online reward
& $>1536$
& 97.9 \\

$\pi_{\mathrm{RL}}$-Flow-Noise~\cite{chen2025pirl}
& Online reward
& $>1536$
& 98.3 \\

$\pi$-StepNFT~\cite{wang2026pi}
& Online reward
& $>1536$
& 94.0 \\

\bottomrule
\end{tabular}
\end{adjustbox}
\end{table}

We further compare Flow-GRO with online RL as another approach to policy optimization. Across these reported results, Flow-GRO achieves the highest average success rate among the listed variants using a single policy jointly trained from demonstrations. 
This indicates that low-cost demonstration-based source optimization can achieve results comparable to those of expensive online RL training.

Based on Tables~\ref{tab:flow_matching_comparison}
and~\ref{tab:efficiency_comparison}, we summarize two conclusions:

\noindent\textbf{Conclusion 1.}
Flow-GRO's particular combination formulation is the best.

\noindent\textbf{Conclusion 2.}
Flow-GRO transfers to $\pi_{0.5}$ while retaining strong task performance and training efficiency.

\begin{table}[!t]
\centering
\caption{
\textbf{Reported LIBERO success rates (\%).} Best and second-best values are bold and underlined.
}
\label{tab:libero_main_results}

\footnotesize
\setlength{\tabcolsep}{5pt}
\renewcommand{\arraystretch}{0.90}

\begin{tabular}{@{}lcccccc@{}}
\toprule
\textbf{Method}
& \textbf{Backbone}
& \textbf{Spatial}
& \textbf{Object}
& \textbf{Goal}
& \textbf{Long}
& \textbf{Avg.} \\
\midrule

\multicolumn{7}{@{}l}{
\textit{\textbf{General Imitation-Trained VLA Policies}}
} \\
\addlinespace[0.5pt]

OpenVLA-OFT~\cite{kim2025fine}
& 7B
& 97.6
& 98.4
& 97.9
& 94.5
& 97.1 \\

$\pi_0$~\cite{black2024pi0}
& 3B
& 96.8
& 98.8
& 95.8
& 85.2
& 94.2 \\

$\pi_{0.5}$~\cite{physicalintelligence2025pi05}
& 3B
& 98.8
& 98.2
& 98.0
& 92.4
& 96.9 \\

VLA-Adapter-Pro~\cite{wang2026vla}
& 0.5B
& \textbf{99.6}
& \underline{99.6}
& 98.2
& 96.4
& 98.5 \\

\midrule

\multicolumn{7}{@{}l}{
\textit{\textbf{Conditioned-Source Generative Policies}}
} \\
\addlinespace[0.5pt]

Cocos~\cite{dong2026conditioning}
& --
& 97.5
& 99.1
& 93.8
& 88.7
& 94.8 \\

ResVLA~\cite{zhong2026noise}
& 2B
& 96.0
& \textbf{100.0}
& 97.4
& 92.8
& 96.6 \\

\midrule

\multicolumn{7}{@{}l}{
\textit{\textbf{Offline Feedback-Based Optimization}}
} \\
\addlinespace[0.5pt]

NORA-1.5~\cite{hung2025nora}
& 3B
& 98.0
& 96.0
& 95.4
& 90.5
& 95.0 \\

ARFM~\cite{zhang2026balancing}
& 3B
& 95.8
& 95.0
& 94.9
& 82.6
& 92.1 \\

\midrule

\multicolumn{7}{@{}l}{
\textit{\textbf{Online Environment-Based Optimization}}
} \\
\addlinespace[0.5pt]

SimpleVLA-RL~\cite{li2025simplevla}
& 7B
& \underline{99.4}
& 99.1
& \underline{99.2}
& \textbf{98.5}
& \underline{99.1} \\

$\pi_{\mathrm{RL}}$~\cite{chen2025pirl}
& 3B
& \textbf{99.6}
& \textbf{100.0}
& \textbf{99.6}
& 94.0
& 98.3 \\

\midrule

\multicolumn{7}{@{}l}{
\textit{\textbf{World-Model-Based Optimization}}
} \\
\addlinespace[0.5pt]

World-Env~\cite{xiao2025world}
& 7B
& 87.6
& 86.6
& 86.4
& 57.8
& 79.6 \\

WoVR~\cite{jiang2026wovr}
& 7B
& 98.8
& 98.8
& 94.8
& 91.4
& 96.0 \\

\midrule

\multicolumn{7}{@{}l}{
\textit{\textbf{Demonstration-Based Source Optimization}}
} \\
\addlinespace[0.5pt]

\rowcolor{flowbg}
\textbf{Flow-GRO (Ours)}
& \textbf{0.5B}
& \textbf{99.6}
& \textbf{100.0}
& \underline{99.2}
& \underline{98.0}
& \textbf{99.2} \\

\bottomrule
\end{tabular}
\end{table}

\subsection{Performance in Simulation Tasks}

\noindent\textbf{Benchmark.}
We evaluate on LIBERO~\cite{liu2023libero}, which comprises four suites: Spatial, Object, Goal, and Long.

\noindent\textbf{Baselines.}
We compare Flow-GRO with recent methods spanning general imitation-trained VLAs, conditioned-source policies, and policies optimized with offline, online, or world-model feedback.

\noindent\textbf{Metrics.}
Each task is evaluated over 50 trials. We report success rates and the average across the four suites.

\noindent\textbf{Results.}
Among the results listed in Table~\ref{tab:libero_main_results},
Flow-GRO achieves the highest reported four-suite average of 99.2\%, followed by SimpleVLA-RL at 99.1\%. At the reported 0.5B language backbone scale, Flow-GRO exceeds VLA-Adapter-Pro by 0.7 percentage points and achieves at least 98.0\% on every suite.

Among conditioned-source baselines, Flow-GRO exceeds Cocos and ResVLA by 4.4 and 2.6 points on average. The advantage is most pronounced on LIBERO-Long, where the margins remain 9.3 and 5.2 points. Its 98.0\% success is the highest reported among the listed methods without online environment-based optimization and the second-highest result overall.

\subsection{Performance in Real-World Tasks}
\label{sec:real_world}

\noindent\textbf{Setup and Data Collection.}
We evaluate Flow-GRO on a Franka Research 3 robot using a wrist-mounted Intel RealSense D405 camera and an external Intel RealSense D435 camera. For each task, we collect 200 demonstrations through SpaceMouse teleoperation. All methods use the same demonstrations, converted to the data format required by each implementation.

\begin{figure}[!t]
    \centering
    \includegraphics[width=0.62\linewidth]{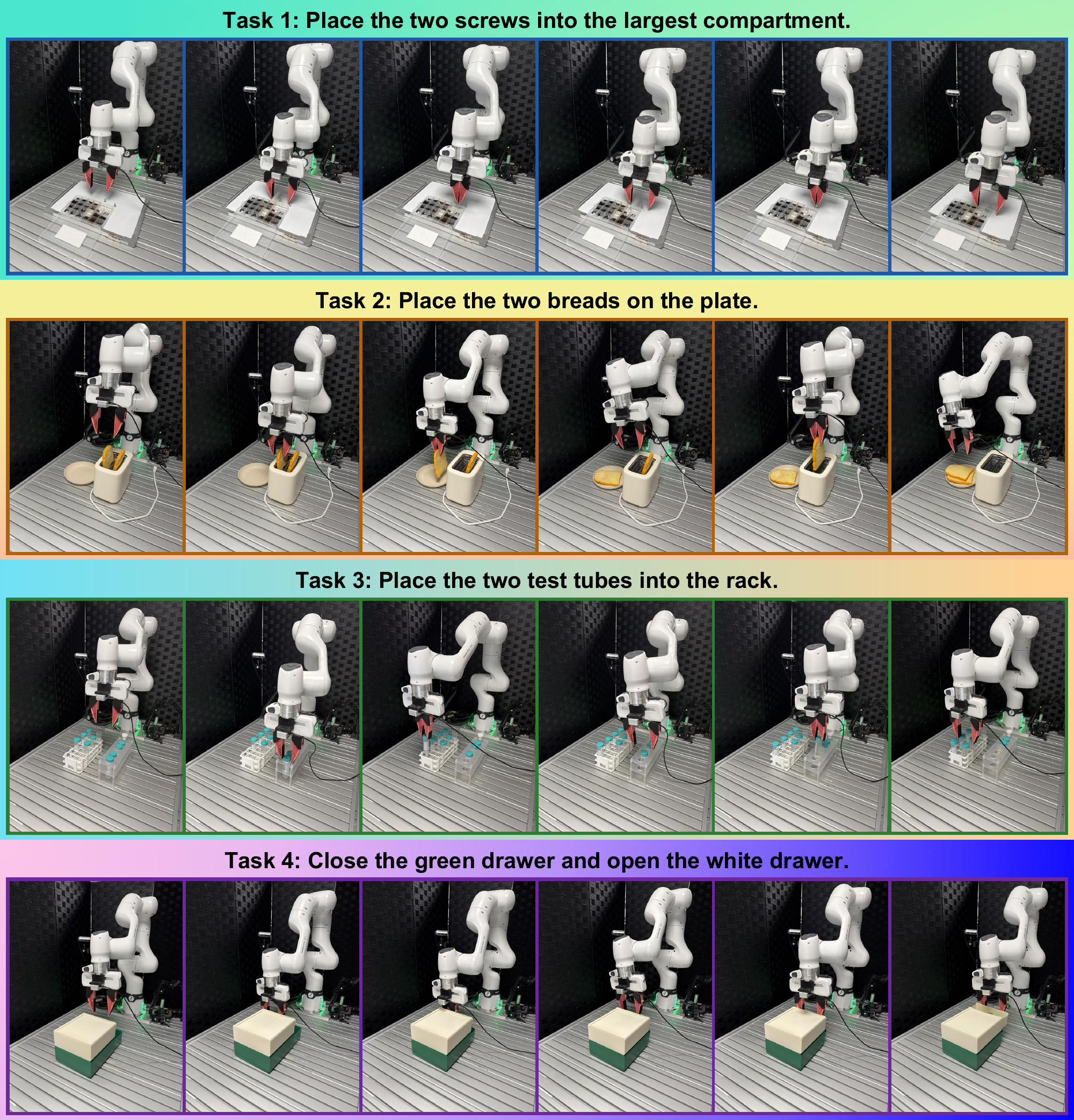}
    \caption{\textbf{Representative execution sequences for the four real-world tasks.}}
    \label{fig:real_robot_tasks}
\end{figure}

\noindent\textbf{Tasks.}
Fig.~\ref{fig:real_robot_tasks} shows the four real-world tasks. These tasks cover attribute grounding, repeated object manipulation, precision insertion, and articulated-object interaction.

\noindent\textbf{Evaluation Protocol.}
For each method and task, we conduct training and evaluation using three seeds, with each run consisting of 20 episodes. We report the average success rate over 60 episodes. For multi-task evaluation, one policy is trained jointly on all four tasks and evaluated on each task.  We report the average success rate across the four tasks.

\begin{table}[t]
\centering
\caption{\textbf{Success rates (\%) on real-world tasks.}}
\label{tab:real_robot_results}
\scriptsize
\setlength{\tabcolsep}{2.8pt}
\renewcommand{\arraystretch}{0.92}

\begin{adjustbox}{max width=\columnwidth}
\begin{tabular}{@{}lcccccc@{}}
\toprule
\textbf{Method}
& \textbf{Task1}
& \textbf{Task2}
& \textbf{Task3}
& \textbf{Task4}
& \textbf{Avg.}
& \textbf{Multi-Task} \\
\midrule
VLA-Adapter-Pro~\cite{wang2026vla}
& 23.3 & 43.3 & 38.3 & 48.3 & 38.3 & 5.0 \\
$\pi_0$~\cite{black2024pi0}
& 3.3 & 8.3 & 1.7 & 10.0 & 5.8 & 23.3 \\
$\pi_{0.5}$~\cite{physicalintelligence2025pi05}
& 13.3 & 46.7 & 3.3 & 16.7 & 20.0 & 24.2 \\
\midrule
\rowcolor{flowbg}
\textbf{Flow-GRO (Ours)}
& \textbf{51.7}
& \textbf{65.0}
& \textbf{46.7}
& \textbf{93.3}
& \textbf{64.2}
& \textbf{38.3} \\
\bottomrule
\end{tabular}
\end{adjustbox}
\end{table}

\noindent\textbf{Results.}
Table~\ref{tab:real_robot_results} shows that Flow-GRO achieves the best success rate on all four individual tasks. Its average success rate is 64.2\%. VLA-Adapter-Pro is the strongest baseline at 38.3\%. Flow-GRO improves this average by 25.9 points. The task-level margin over the best baseline ranges from 8.4 points on Task~3 to 45.0 points on Task~4.

Flow-GRO also achieves the best result in the joint multi-task setting. A single Flow-GRO policy reaches 38.3\% and the strongest baseline $\pi_{0.5}$ reaches 24.2\%. Flow-GRO exceeds it by 14.1 points. The advantage therefore remains when all four instructions share one policy.

Based on Tables~\ref{tab:libero_main_results} and~\ref{tab:real_robot_results}, we summarize the conclusions:

\noindent\textbf{Conclusion 3.}
Flow-GRO achieves the highest average LIBERO performance at the 0.5B language-backbone scale and achieves the strongest single-task and multi-task real-world results among the evaluated methods.

\subsection{Ablation Experiments}
\label{sec:ablation}

With all other components fixed, we ablate GRO, APOS--ASA, and
Attention Memory. We also evaluate an end-to-end (E2E) predicted-mean terminal-reweighting control that retains APOS, ASA, and Attention Memory, disables candidate comparison, and minimizes
$\mathcal L_{\mathrm{TR}}
=
\mathcal L_{\mathrm{path}}
+
J_t(\mu_t)$, where
$J_t(\mu_t)=\rho(Z_{t,K}^{\mu},A_t^\star)$.
Unlike GRO's additional gradient, which is restricted to the
$\mu_t$ pathway, this objective backpropagates through the complete
predicted-mean generation graph. We additionally vary
$\lambda_{\mathrm{GRO}}$ on LIBERO-Long.

\begin{table}[t]
\centering
\caption{\textbf{Full-policy ablations and signal controls on LIBERO-Long.}}
\label{tab:ablation_summary}
\scriptsize
\setlength{\tabcolsep}{2.6pt}
\renewcommand{\arraystretch}{0.92}

\resizebox{\ifdim\width>\linewidth\linewidth\else\width\fi}{!}{%
\begin{tabular}{@{}l c @{\hspace{1.5em}} c c@{}}
\toprule
\multicolumn{2}{c}{\textbf{Component / Signal Ablation}}
&
\multicolumn{2}{c}{\textbf{Weight Sensitivity}} \\
\cmidrule(r){1-2}
\cmidrule(l){3-4}
\textbf{Configuration} & \textbf{Long}
&
\textbf{$\lambda_{\mathrm{GRO}}$} & \textbf{Long} \\
\midrule

\rowcolor{flowbg}
\textbf{Flow-GRO (Ours)}
& \textbf{98.0}
& 0
& 96.6 \\

E2E terminal reweighting (no GRO)
& 96.6
& 0.1
& 97.4 \\

w/o GRO
& 96.6
& 0.01
& 97.6 \\

w/o APOS and ASA
& 97.2
& \textbf{0.001}
& \textbf{98.0} \\

w/o Attention Memory
& 96.8
& \multicolumn{2}{c}{--} \\

\bottomrule
\end{tabular}
}
\end{table}

Flow-GRO reaches 98.0\%. Both the no-GRO variant and the unit-weight E2E terminal-reweighting control reach 96.6\%, leaving a 1.4-point gap to the full policy. Removing APOS--ASA or Attention Memory gives 97.2\% and 96.8\%.

Success is 97.4\%, 97.6\%, and 98.0\% for
$\lambda_{\mathrm{GRO}}\in\{10^{-1},10^{-2},10^{-3}\}$, 
and 96.6\% when $\lambda_{\mathrm{GRO}}=0$. We use
$\lambda_{\mathrm{GRO}}=10^{-3}$ in the complete policy.

Based on Fig.~\ref{fig:design_results} and
Table~\ref{tab:ablation_summary}, we summarize the conclusions:

\noindent\textbf{Conclusion 4.}
Each selected component improves the full policy. GRO outperforms
both the no-GRO variant and the unit-weight terminal-reweighting
control.

\section{Conclusions}

We introduced Flow-GRO, a conditioned-source action head that compares paired candidate starts through their terminal actions and updates the predicted source mean with group-relative weights. Linear path-state matching trains the conditional source distribution and the source-to-action process, APOS and ASA provide action modeling, and Attention Memory conditions action generation on recent execution history. Candidate groups are used only during training, whereas inference follows a single deterministic path. Experiments show gains in simulation, transfer to another flow-matching VLA, and real-world manipulation.

\bibliographystyle{ieeenat_fullname}
\bibliography{main}

\clearpage

\appendix
\begin{center}
  {\sffamily\bfseries\Large\color{PineInk}Appendix}
\end{center}

\section{Implementation and Training Details}
\label{app:implementation}

This section reports implementation settings for the formulation
in Sec.~\ref{sec:method}. Table~\ref{tab:training_details} lists the optimization configuration, while Table~\ref{tab:model_details} summarizes the model and Flow-GRO hyperparameters used in the primary LIBERO experiments.

\subsection{Training Details}

The pretrained dense backbone weights remain fixed, while the LoRA adapters, action-query embeddings, proprioceptive projector, and complete Flow-GRO action head are optimized. The corresponding optimization settings are summarized in Table~\ref{tab:training_details}.

\subsection{Hyperparameter Details}

The concrete model dimensions and Flow-GRO hyperparameters corresponding to the formulation in Sec.~\ref{sec:method} are listed in Table~\ref{tab:model_details}.

\subsection{Transfer to \texorpdfstring{$\pi_{0.5}$}{pi0.5}}
\label{app:pi05_transfer}

\noindent\textbf{Architecture Adaptation.}
We transfer the full Flow-GRO design to $\pi_{0.5}$ by
adapting its components to the native backbone and action
head. The action head's positional encoding and action-token
attention provide the execution-position information and
action interactions targeted by APOS and ASA. We retain
these native mechanisms to implement the action-modeling
part of Flow-GRO.

\noindent\textbf{Source Learning and Generation.}
The source predictor combines contextualized current image
and language features with the robot state to predict a
diagonal Gaussian over the action chunk. We unroll the
native action head for $K=10$ Euler updates and apply
Smooth L1 supervision to linear path-state targets.
The path loss averages $J=4$ sampled paths and adds a
predicted-mean path with unit weight. GRO evaluates two
antithetic pairs of candidate starts ($G=4$) through the
complete generator and uses their relative terminal-action
errors to update the source mean. Gradients are stopped
through candidate generation and scoring, while the
source-conditioning features remain differentiable.
We use $\kappa=1$ and $\lambda_{\mathrm{GRO}}=10^{-3}$.

\noindent\textbf{History Conditioning.}
A one-layer attention module compresses the previous
$W=8$ actions, their validity indicators, and the current
context into $M=2$ memory tokens. At each generation step,
action tokens attend to these memory tokens and receive
the resulting residual before entering the native action
head. History conditions action generation and is
excluded from source prediction.

\noindent\textbf{Training and Evaluation.}
We initialize from \texttt{pi05\_base} and jointly fine-tune
the backbone, action head, and added modules on
demonstrations from all four LIBERO suites. Training uses
eight A800 GPUs with a global batch size of 192.
We evaluate the EMA parameters at 5,000 optimizer steps,
using an EMA decay of 0.999. At inference, generation starts from the predicted source mean, performs ten updates, and executes the full
ten-action chunk before replanning. The history buffer
contains executed actions and is reset between episodes.

We evaluate the same jointly trained policy on all four
suites using 50 trials per task, totaling 500 trials per
suite. Table~\ref{tab:pi05_suite_results} reports the
suite-level results. The policy succeeds in 1,968 of
2,000 trials and achieves a four-suite average success
rate of 98.4\%.

\begin{table}[!htbp]
    \centering
    \caption{\textbf{LIBERO success rates (\%) of Flow-GRO transferred to $\pi_{0.5}$.}}
    \label{tab:pi05_suite_results}
    \footnotesize
    \setlength{\tabcolsep}{3pt}
    \renewcommand{\arraystretch}{1.0}
    \begin{tabular}{@{}lcccccc@{}}
        \toprule
        \textbf{Method} &
        \textbf{Backbone} &
        \textbf{Spatial} &
        \textbf{Object} &
        \textbf{Goal} &
        \textbf{Long} &
        \textbf{Avg.} \\
        \midrule
        $\pi_{0.5}$ &
        3B &
        98.8 &
        98.2 &
        \textbf{98.0} &
        92.4 &
        96.9 \\
        \rowcolor{flowbg}
        $\pi_{0.5}$ + Flow-GRO &
        3B &
        \textbf{99.2} &
        \textbf{99.4} &
        97.8 &
        \textbf{97.2} &
        \textbf{98.4} \\
        \bottomrule
    \end{tabular}
\end{table}

\section{Progressive Design Study}
\label{app:progressive}

This section details the alternatives evaluated in Questions~1.1--1.3. The study follows the progressive order introduced in Sec.~\ref{sec:design_study}, with the source-comparison design selected in Question~1.1 retained in Question~1.2 and the action-modeling design selected there retained in Question~1.3. The source-comparison formulations are illustrated in Fig.~\ref{fig:q1_1_formulations}, the placement of APOS and ASA is shown in Fig.~\ref{fig:q1_2_formulations}, and the history-conditioning designs are summarized in Fig.~\ref{fig:q3_history_routing}. Their aggregate LIBERO-Long results are reported in Fig.~\ref{fig:design_results}. We retain the notation of Sec.~\ref{sec:method} and describe the defining operation of each variant.

\subsection{Source Comparison}

Question~1.1 varies where an alternative is introduced, when its quality is evaluated, and which computation receives the resulting comparison signal. The six formulations below correspond to Fig.~\ref{fig:q1_1_formulations}(a)--(f).

\noindent\textbf{Path-State Baseline.}
The reference formulation is trained only with $\mathcal L_{\mathrm{path}}$. Its sampled source paths and predicted-mean path are supervised independently against their prescribed linear path states. No additional term compares their terminal actions or constructs a relative update among alternative starts, updates, or endpoints.

\noindent\textbf{Counterfactual Refinement.}
Counterfactual refinement evaluates whether applying a selected source-to-action update improves its current path. At each designated update position, two continuations are constructed from the same detached action state. The skip continuation omits the current update, whereas the apply continuation uses the predicted update. Both then follow the same remaining source-to-action updates under the same action condition. A one-sided hinge penalizes the apply continuation when it fails to reduce the completion error relative to the fixed skip continuation by the prescribed margin. The same comparison is applied to the sampled source paths and the predicted-mean path. This formulation therefore evaluates the contribution of one predicted update rather than comparing alternative source starts.

\begin{table}[!htbp]
\centering
\caption{\textbf{Training settings for the primary experiments.}}
\label{tab:training_details}
\small
\setlength{\tabcolsep}{4pt}
\renewcommand{\arraystretch}{1.06}
\begin{tabular}{@{}lc@{}}
\toprule
Setting & Value \\
\midrule
Optimizer & AdamW \\
Learning rate & $2\times10^{-4}$ \\
Weight decay & $10^{-5}$ \\
Global batch size & $64$ \\
LoRA rank & $64$ \\
Gradient clipping & $1.0$ \\
Numerical precision & bfloat16 with TF32 \\
\bottomrule
\end{tabular}
\end{table}

\noindent\textbf{Endpoint Comparison.}
Endpoint comparison introduces alternatives after source-to-action generation has been completed. It first obtains the terminal action from the predicted-mean path and constructs a fixed-variance candidate group around a detached copy of that output. Each candidate is compared directly with the expert action and undergoes no additional source-to-action updates. The terminal errors are normalized within the candidate group, and the fixed candidates are then scored relative to the current predicted endpoint. The resulting signal can therefore propagate through the predicted endpoint and its upstream source-to-action computation. The compared variable is the generated endpoint rather than the source initialization or an intermediate update.

\begin{table}[!htbp]
\centering
\caption{\textbf{Flow-GRO hyperparameters for the primary experiments.}}
\label{tab:model_details}
\small
\setlength{\tabcolsep}{4pt}
\renewcommand{\arraystretch}{1.06}
\begin{tabular}{@{}lc@{}}
\toprule
Hyperparameter & Value \\
\midrule
Language backbone & Qwen2.5-0.5B \\
Visual encoders & DINOv2 and SigLIP \\
Visual input & Two $224\times224$ views \\
Action chunk & $H=8$, $d_a=7$ \\
Proprioceptive state & $8$ dimensions \\
VLM context & Final four layers, separately mixed \\
Action-head width & $d_h=1024$ \\
Source-to-action map & $K=4$, $\eta_k=1/4$, $B=6$, 16 heads \\
Path-state matching & $J=4$, $\lambda_\mu=1$ \\
Smooth L1 threshold & $\beta=1$ \\
Source scale & $\log\sigma_t\in[-4,0]$ \\
GRO & $G=4$, $\kappa=1$,
$\lambda_{\mathrm{GRO}}=10^{-3}$ \\
GRO stabilizers & $\epsilon_\alpha=10^{-6}$,
$\epsilon_w=10^{-4}$,
$\delta_e=10^{-5}$ \\
Attention Memory & $W=8$, $M=2$, one layer \\
\bottomrule
\end{tabular}
\end{table}

\noindent\textbf{Update Comparison.}
Update comparison introduces alternatives at an intermediate source-to-action update. Starting from the same detached action state, it constructs candidate update vectors around the predicted update and applies each candidate to that state. The resulting action states are then completed through the same remaining source-to-action updates. Candidate quality is measured by its terminal-error improvement over the corresponding skip-update continuation, and the group-relative signal acts through the predicted update. 
This formulation therefore compares candidate update choices while
keeping the preceding source-to-action path, action condition, and
remaining suffix fixed.

\noindent\textbf{Learned-Source Comparison.}
Learned-source comparison reuses the reparameterized starts sampled
from $q_\phi(Z_{t,0}\mid c_t^{\mathrm{src}})$ for linear path-state matching. Each sampled start is completed through the full source-to-action process under the same action condition, and its terminal-action error defines its relative quality within the group. The fixed starts are then scored under the learned diagonal Gaussian. Because this score depends on both the predicted mean and log standard deviation, the comparison can directly update both source location and source scale. Its comparison geometry is therefore determined by the learned dispersion $\sigma_t$.

\noindent\textbf{Predicted-Mean Candidate Comparison.}
Predicted-mean candidate comparison separates source comparison from the source samples used by linear path-state matching. It constructs a separate group of paired candidates around a detached copy of the predicted source mean. The perturbation scale adapts to the current mean-to-expert discrepancy rather than to the learned source dispersion. Each candidate is completed through the same $K$-step source-to-action process under the same action condition and is scored by its terminal-action error within the candidate group. The resulting relative signal acts only through the predicted source mean, while $\sigma_t$ continues to control source sampling for $\mathcal L_{\mathrm{path}}$. This is the formulation retained as GRO and formalized in Sec.~\ref{sec:flowgro}.

The selected predicted-mean candidate formulation introduces
alternatives at the beginning of generation but evaluates their
quality after complete generation. Question~1.2 therefore examines
how the resulting action should be modeled within the same source-to-action process.

\subsection{Action Modeling}

Question~1.2 retains the selected predicted-mean candidate comparison from Question~1.1 and varies how the $H$ action representations are organized within the $K$-step source-to-action process. The APOS--ASA structure selected by the study is shown in Fig.~\ref{fig:q1_2_formulations}. The remaining configurations are obtained by independently disabling APOS, ASA, or both. All four configurations retain the update-stage signals $k$ and $\tau_k$, together with the multimodal cross-attention and feed-forward computations in each action block.

\noindent\textbf{Base.}
The base formulation fuses each intermediate action state with the position-shared generation-progress encoding $E_\tau(\tau_k)$ and retains the blockwise update-step modulation $E_k(k)$. The resulting $H$ future-action representations are processed by the action blocks without a learned execution-position table and without self-attention across future positions. The source-to-action process therefore uses action content, update-stage information, and the base action condition, but provides neither explicit execution-position identity nor direct information exchange across the action horizon.

\noindent\textbf{APOS Only.}
The APOS-only formulation adds a learned Action Positional Embedding after action-progress fusion and before the action blocks. The $h$-th row identifies the $h$-th future execution position, and the same position table is reused throughout all $K$ source-to-action updates. The table is initialized to zero. ASA remains disabled, so the future-action representations receive persistent execution-position identities without directly exchanging information across the action horizon.

\noindent\textbf{ASA Only.}
The ASA-only formulation does not add APOS. Instead, each action block applies pre-normalized multi-head self-attention across the $H$ future-action representations before multimodal cross-attention. The self-attention output enters through an independent scalar residual gate initialized to zero. This formulation enables direct information exchange across future actions without introducing a separate learned execution-position embedding.

\noindent\textbf{APOS and ASA.}
The combined formulation adds APOS after action-progress fusion and applies ASA in every action block before multimodal cross-attention. APOS first assigns an execution-position identity to each future action, after which ASA allows the position-aware representations to exchange information across the action horizon. Both contributions vanish at initialization because the APOS table and ASA residual gates are initialized to zero. This is the structure shown in Fig.~\ref{fig:q1_2_formulations} and retained for Question~1.3.

Having established how future actions are identified and coordinated, Question~1.3 next examines how recent execution should enter the same source-to-action policy.

\subsection{History Conditioning}

Question~1.3 retains predicted-mean candidate comparison together with the APOS--ASA action-modeling design and varies how recent execution history conditions the policy. The six designs correspond to Fig.~\ref{fig:q3_history_routing}(a)--(f). Where action history is enabled, the implementation retains a window of recent normalized actions. Histories shorter than the configured window are left-padded with zeros, and each route receives the corresponding validity indicators.

\noindent\textbf{No History.}
The reference formulation does not provide previous actions or robot states to the policy. The source condition and base action condition are constructed only from the current observation, instruction, and robot state. The subsequent source-to-action updates therefore receive no cross-step execution information.

\noindent\textbf{Source Condition.}
The source-side route concatenates each historical action with its validity indicator and flattens the complete history window. An MLP maps the flattened sequence to one source-side history embedding, which is added to the pooled source representation before predicting the source mean and log standard deviation. When no valid action history is available, a learned start-of-history embedding replaces this history embedding. The action condition and VLM feature stream remain unchanged. We evaluate this route with history windows of $W=8$ and $W=16$, thereby varying the temporal extent of the information used for source placement.

\noindent\textbf{Action Condition.}
The action-condition route retains one representation for each history position. Although Fig.~\ref{fig:q3_history_routing}(c) denotes these representations as raw history tokens, ``raw'' here indicates that the $W$ history positions are retained rather than compressed into a fixed-size summary. In the implementation, each action and validity indicator is first projected to the action hidden width and augmented with learned history-position and token-type embeddings. Unavailable positions are zeroed, and the resulting tokenwise history representations are appended to the base action condition through a zero-initialized scalar gate. The resulting effective action condition is reused throughout all $K$ source-to-action updates, while the source condition and VLM feature stream remain unchanged.

\noindent\textbf{VLM Feature Stream.}
The VLM-stream route projects the same masked action-history sequence to the VLM hidden width and augments it with learned history-position and token-type embeddings. After the pretrained backbone features have been extracted, the gated history tokens are appended to each selected VLM hidden-state sequence before the role-specific source and action-conditioning mixtures are formed. History can therefore affect both source prediction and action conditioning through their VLM-derived representations. This route augments the extracted VLM feature stream. The history tokens are not processed by the pretrained vision-language backbone.

\noindent\textbf{Source and Action Conditions.}
This formulation constructs a shared action-state history summary from recent actions, action differences, robot states, robot-state differences, and their validity indicators. A one-layer Transformer first encodes the temporal sequence together with a learned start token. Four learned queries then attend to the encoded sequence, and their outputs are averaged and projected to a fixed-size summary. Through a zero-initialized gate, the same summary is added to the pooled source representation and broadcast across all action-conditioning tokens. The compressed history representation therefore affects both where generation begins and how the subsequent source-to-action updates proceed.

\noindent\textbf{Attention Memory.}
Attention Memory begins from the position-aware, masked history representations used by the action-condition route, but conditions their compression on the current base action condition. A summary of the base action condition, $M$ learned memory queries, and the valid history representations are jointly processed by a one-layer Transformer encoder. Only the memory-query outputs are retained. These current-conditioned memory tokens are appended through a zero-initialized scalar gate to the base action condition, producing the effective action condition used throughout all $K$ source-to-action updates. The source condition and VLM feature stream remain unchanged.

Unlike direct action-condition routing, which retains all $W$ tokenwise history representations, Attention Memory compresses valid history into a fixed number of summary tokens conditioned on the current action condition. No separate history or temporal objective is introduced.

The three stages examine distinct design interfaces of the same
policy. Question~1.1 determines what is compared and when its quality is evaluated, Question~1.2 determines how the action is modeled, and Question~1.3 determines how recent execution history conditions the policy. Their quantitative comparison is reported in
Fig.~\ref{fig:design_results}. The selected predicted-mean candidate comparison, APOS--ASA action modeling, and Attention Memory define the final Flow-GRO policy formalized in Sec.~\ref{sec:flowgro}.

\section{Real-World Evaluation}
\label{sec:real_world_appendix}

This section supplements the task episode horizons and detailed task configurations used in the real-world evaluation.

\noindent\textbf{Episode Horizons.}
The four tasks follow the language instructions shown in
Fig.~\ref{fig:real_robot_tasks}. Table~\ref{tab:real_task_horizons}
reports their maximum episode horizons. Within each task, the same horizon is used for all evaluated methods.

\begin{figure*}[t]
    \centering
    \includegraphics[width=\linewidth]{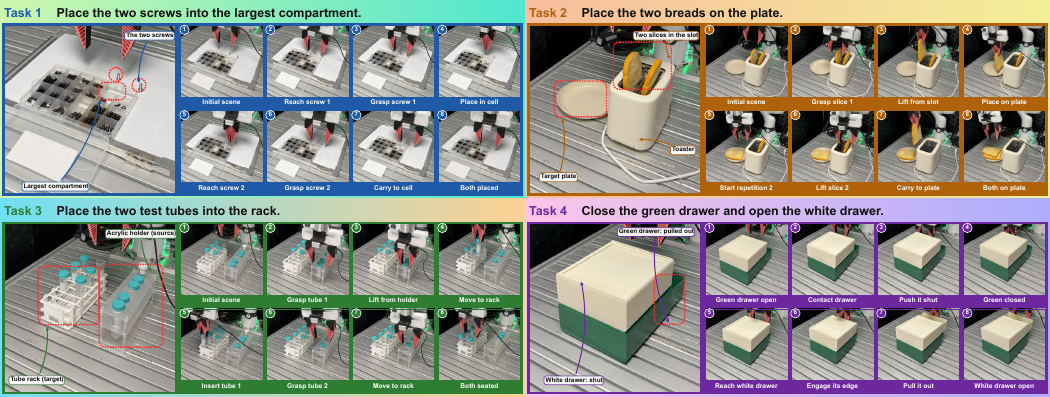}
    \caption{\textbf{Detailed task configurations and representative execution
    stages for the four real-world tasks.}}
    \label{fig:real_task_details}
\end{figure*}

\noindent\textbf{Task Configurations.}
Fig.~\ref{fig:real_task_details} complements the compact execution sequences in Fig.~\ref{fig:real_robot_tasks} with annotated close-up views of the task-relevant objects and target configurations. Each panel also shows eight representative stages from the initial scene to task completion.

Tasks~1--3 each require the completion of two object-level subgoals, but they differ in their target relations and ordering constraints. In Task~1, the policy must identify the largest compartment and place both screws inside it. In Task~2, the two bread objects are removed from the toaster and placed on the target plate. Completion of either task requires both object manipulations. Placing only one object is treated as incomplete execution.

Task~3 additionally imposes a fixed manipulation order. The designated first test tube must be transferred from the acrylic holder and inserted into the tube rack before the second test tube is manipulated and inserted. The task is complete only when both test tubes are seated in the rack in the prescribed order.

Task~4 evaluates ordered articulated-object interaction. The green drawer is initially open and the white drawer is initially closed. The policy must first close the green drawer and then open the white drawer, thereby satisfying both the instructed order and the required terminal drawer states.

\noindent\textbf{Completion Criteria.}
A rollout is considered successful only when the complete language instruction and its associated ordering constraints are satisfied within the corresponding episode horizon. For Tasks~1 and~2, both manipulated objects must reach their designated target relation. For Task~3, both test tubes must be inserted into the rack in the prescribed order. For Task~4, both drawer subgoals must be completed in the specified order. A rollout that reaches the maximum horizon without satisfying the complete task is counted as a failure. The same instruction, completion criterion, ordering constraint, and task horizon are used for every evaluated method.

\begin{table}[!htbp]
\centering
\caption{\textbf{Maximum episode horizons for the real-world tasks.}}
\label{tab:real_task_horizons}
\footnotesize
\setlength{\tabcolsep}{3pt}
\renewcommand{\arraystretch}{1.08}
\begin{adjustbox}{max width=\columnwidth}
\begin{tabular}{@{}c l c@{}}
\toprule
Task & Instruction & Max. Steps \\
\midrule
1 & Place the two screws into the largest compartment. & 300 \\
2 & Place the two breads on the plate. & 520 \\
3 & Place the two test tubes into the rack. & 500 \\
4 & Close the green drawer and open the white drawer. & 300 \\
\bottomrule
\end{tabular}
\end{adjustbox}
\end{table}

\section{Path-State Supervision and Start Invariance}
\label{app:path-state}

This section relates the path-state objective to the behavior of the
finite-step generator. Path-state matching supervises the states
visited by the current generator. Reference-state velocity regression
instead evaluates a prescribed path. We first compare these two
supervision geometries. We then characterize an ideal population
optimum at which the terminal map becomes invariant to source
perturbations within the same context.

\subsection{Reference-State and Generated-State Supervision}

Identify each action in $\mathbb R^{H\times d_a}$ with a vector in
$\mathbb R^D$, where $D=Hd_a$. For a source start $Z_{t,0}$, define
\begin{equation}
U_t^\star=A_t^\star-Z_{t,0},
\quad
\lambda_k=\frac{k}{K},
\quad
\eta_k=\frac1K.
\label{eq:app-reference-velocity}
\end{equation}
The reference path and generated path are
\begin{align}
Z_{t,k}^\star
&=Z_{t,0}+\lambda_k U_t^\star,
\label{eq:app-reference-path}\\
Z_{t,k+1}
&=Z_{t,k}+\eta_k
v_\theta
\left(
Z_{t,k},
k,
\tau_k,
\widetilde C_t^{\mathrm{act}}
\right),
Z_{t,0}=Z_{t,0}^\star.
\label{eq:app-generated-path}
\end{align}
For $k=0,\ldots,K-1$, define
\begin{align}
\varepsilon_{t,k}
&=
v_\theta
\left(
Z_{t,k}^\star,
k,
\tau_k,
\widetilde C_t^{\mathrm{act}}
\right)
-U_t^\star,
\label{eq:app-reference-residual}\\
\delta_{t,k}
&=
v_\theta
\left(
Z_{t,k},
k,
\tau_k,
\widetilde C_t^{\mathrm{act}}
\right)
-U_t^\star.
\label{eq:app-generated-residual}
\end{align}
Let
\begin{equation}
R_{t,k}=Z_{t,k}-Z_{t,k}^\star
\label{eq:app-state-error}
\end{equation}
denote the generated-state error.

\begin{lemma}[Accumulated generated-state residual]
For every $k=1,\ldots,K$,
\begin{equation}
R_{t,k}
=
\frac1K
\sum_{\ell=0}^{k-1}
\delta_{t,\ell}.
\label{eq:app-accumulated-residual}
\end{equation}
\end{lemma}

\par\noindent\textit{Proof.}\enspace
Subtracting
$Z_{t,k+1}^\star=Z_{t,k}^\star+U_t^\star/K$
from Eq.~\eqref{eq:app-generated-path} gives
\begin{equation}
R_{t,k+1}
=
R_{t,k}
+
\frac1K\delta_{t,k}.
\label{eq:app-residual-recursion}
\end{equation}
The initial error is $R_{t,0}=0$.
Repeated substitution gives
Eq.~\eqref{eq:app-accumulated-residual}.
\par\medskip

\begin{proposition}[Fixed-grid consistency]
\label{prop:app-fixed-grid-consistency}
The following statements are equivalent:
\begin{equation}
\begin{aligned}
\varepsilon_{t,k}&=0,
&\qquad k&=0,\ldots,K-1,\\
\delta_{t,k}&=0,
&\qquad k&=0,\ldots,K-1,\\
R_{t,k}&=0,
&\qquad k&=1,\ldots,K.
\end{aligned}
\label{eq:app-fixed-grid-equivalence}
\end{equation}
Equation~\eqref{eq:app-fixed-grid-equivalence} shows that
reference-state velocity regression and generated-state matching
share the same zero-residual solution on the fixed grid.
\end{proposition}

\par\noindent\textit{Proof.}\enspace
Assume $\varepsilon_{t,k}=0$ for every $k$.
The predicted velocity at each reference state equals $U_t^\star$.
The generated and reference paths share the same initial state.
Induction gives
$Z_{t,k}=Z_{t,k}^\star$
and
$\delta_{t,k}=0$
at every step.

Next assume $\delta_{t,k}=0$ for every $k$.
Equation~\eqref{eq:app-accumulated-residual} gives
$R_{t,k}=0$.
The generated and reference states then coincide, which also gives
$\varepsilon_{t,k}=0$.

Finally assume $R_{t,k}=0$ for every supervised state.
Equation~\eqref{eq:app-residual-recursion}, together with
$R_{t,k+1}=R_{t,k}=0$, gives $\delta_{t,k}=0$. This establishes the equivalence.
\par\medskip

\begin{figure}[!t]
    \centering
    \includegraphics[width=0.62\linewidth]{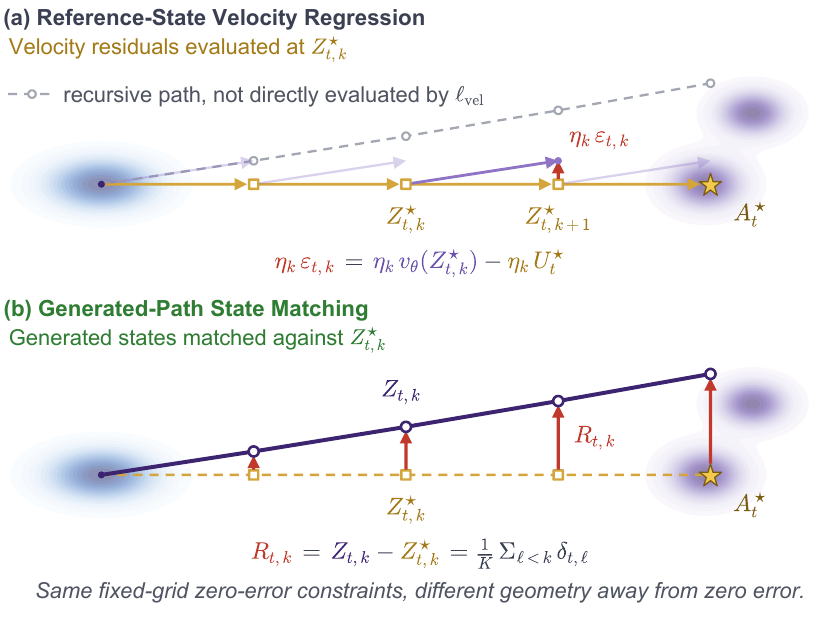}
    \caption{
    \textbf{Reference-state velocity regression and generated-state matching
    share the same fixed-grid zero-residual solution.}
    They evaluate different states away from that solution.
    The symbols follow
    Eqs.~\eqref{eq:app-reference-residual} to
    \eqref{eq:app-accumulated-residual}.
    }
    \label{fig:psfm-supervision-geometry}
\end{figure}

Figure~\ref{fig:psfm-supervision-geometry} illustrates the difference
away from the shared zero-residual solution. Velocity regression
evaluates the prescribed reference states. Path-state matching
evaluates the states produced by the current generator.

\noindent\textbf{Implication for Flow-GRO.}
Proposition~\ref{prop:app-fixed-grid-consistency} shows that reference-state velocity regression and generated-path state matching share the same fixed-grid zero-residual solution, while their off-solution supervision differs. Velocity regression evaluates the field on prescribed path states, whereas path-state matching directly supervises the recursively generated states used by the finite-step source-to-action map. Path-state matching therefore aligns training with the same recursive process used for candidate completion and deterministic inference.

\subsection{Start Invariance at an Ideal Population Optimum}

Let
\begin{equation}
x_t=
\left(
\xi_t,
\mathcal H_t^a,
\nu_t^a
\right)
\label{eq:app-conditioning-information}
\end{equation}
denote the conditioning information available to the policy.
We write $\widetilde C_t^{\mathrm{act}}(x_t)$ for the effective
action condition constructed from $x_t$. The source condition and
the effective action condition are deterministic functions of
$x_t$.

\begin{proposition}[Terminal start invariance]
\label{prop:app-terminal-start-invariance}
Fix the conditioning representations and the source distribution used by path-state matching, and assume that it satisfies the conditional independence relation in Eq.~\eqref{eq:app-source-target-independence}.
\begin{equation}
Z_{t,0}
\perp
A_t^\star
\mid
x_t.
\label{eq:app-source-target-independence}
\end{equation}
Here $Z_{t,0}$ denotes a start drawn from the conditional source used by $\mathcal{L}_{\mathrm{path}}$.
This relation holds for the learned source, including the predicted-mean start, because $\mu_t$ and $\sigma_t$ depend only on $x_t$ and the noise is sampled independently.
GRO proposals instead use a demonstration-dependent radius and are
analyzed separately.
For each $k=1,\ldots,K$, let $c_k(x_t)$ be the unique
coordinatewise minimizer of
\begin{equation}
c
\mapsto
\mathbb E
\left[
\rho
\left(
c,
\lambda_kA_t^\star
\right)
\mid
x_t
\right].
\label{eq:app-stage-center}
\end{equation}
Assume that, using their available conditioning information, the stage maps can jointly realize
\begin{equation}
Z_{t,k}^{\mathrm{opt}}
=
(1-\lambda_k)Z_{t,0}
+
c_k(x_t)
\label{eq:app-start-invariant-stages}
\end{equation}
on the source support.
This family minimizes the population path-state risk.
Since $\lambda_K=1$,
\begin{equation}
F_\theta^{(K)}
\left(
z,
\widetilde C_t^{\mathrm{act}}(x_t)
\right)
=
c_K(x_t),
\label{eq:app-terminal-start-invariance}
\end{equation}
so the terminal action is invariant to source perturbations within
the same context.
\end{proposition}

\par\noindent\textit{Proof.}\enspace
Fix $x_t$ and $Z_{t,0}=z$.
Since Smooth L1 depends on the difference between its arguments, the
stage risk can be written as
\begin{equation}
\mathbb E
\left[
\rho
\left(
Z_{t,k}-(1-\lambda_k)z,
\lambda_kA_t^\star
\right)
\middle|
x_t,
Z_{t,0}=z
\right].
\label{eq:app-stage-risk-shifted}
\end{equation}
Conditional independence makes the distribution of
$\lambda_kA_t^\star$ independent of $z$.
The unique minimizer of the shifted variable is therefore $c_k(x_t)$.
Joint realizability minimizes all supervised stages at the same time.
The identity $\lambda_K=1$ removes the source term at the terminal
stage.
\par\medskip

\begin{remark}[GRO fixed-point compatibility]
At the jointly realizable population optimum characterized by
Proposition~\ref{prop:app-terminal-start-invariance}, the
context-dependent terminal output $c_K(x_t)$ is invariant to the
sampled source start. Paired candidates therefore have identical
terminal errors, so GRO contributes no additional source-mean
update at this fixed point. Away from the fixed point, GRO uses
gated pairwise terminal-error differences to update the predicted
source mean.
\end{remark}

\subsection{Path-State Gradients and GRO}

For a fixed training example, effective action condition, and source-to-action map, define the terminal imitation objective
\begin{equation}
J_t(z)
=
\rho
\left(
F_\theta^{(K)}
\left(
z,
\widetilde C_t^{\mathrm{act}}
\right),
A_t^\star
\right).
\label{eq:app-terminal-objective}
\end{equation}
The predicted-mean path in
Eq.~\eqref{eq:method:path-state-loss} already contributes the
terminal gradient
\begin{equation}
\frac{\lambda_\mu}{K}
\nabla J_t(\mu_t).
\label{eq:app-mean-terminal-gradient}
\end{equation}
GRO evaluates the same terminal objective at paired starts around the
detached mean.
At the source output,
\begin{equation}
-\nabla_{\mu_t}^{\mathrm{src}}
\mathcal L_{\mathrm{train}}
=
-\nabla_{\mu_t}^{\mathrm{src}}
\mathcal L_{\mathrm{path}}
+
\lambda_{\mathrm{GRO}}d_t.
\label{eq:app-combined-source-signal}
\end{equation}
The two branches share the expert action target but use different
training constructions. Path-state supervision differentiates the
sampled and predicted-mean trajectories against their prescribed
linear paths. With the source scale, action condition, and
generator fixed, the sampled contribution averages trajectory
gradients over starts drawn from the learned Gaussian. When
differentiation and expectation can be interchanged, this average
corresponds to the gradient of the Gaussian-smoothed path risk with
respect to its mean.

GRO instead forms paired candidates around the detached mean at Euclidean radius $\alpha_t\sqrt D$, where $\alpha_t$ is set by Eq.~\eqref{eq:method:gro-candidates} from the mean-to-expert discrepancy rather than the learned dispersion $\sigma_t$.
Candidate errors are centered and standardized within the group, and the update is gated by the group error variation. In the realized antithetic direction, the group-mean term cancels. Each pair is weighted by its own error difference, while the full group determines $s_{e,t}$ and the activity gate. The resulting comparison signal updates the predicted mean without differentiating through candidate completion.

\section{Analysis of the GRO Source Update}
\label{app:gro-analysis}

This section analyzes the source-space geometry induced by the group-relative candidate comparison in Sec.~\ref{sec:flowgro}. We first establish the surrogate's score representation and exact antithetic form. We then relate the expected raw direction to the gradient of a finite-radius smoothed terminal objective and analyze normalization, variance, and gating. The finite-difference interpretation follows from the paired candidate construction and serves as a geometric characterization of the comparison update.

\subsection{Setup and Score Representation}

Let
\begin{equation}
\bar\mu_t
=
\operatorname{sg}(\mu_t),
\quad
\alpha_t
=
\max
\left\{
\kappa
\frac{
\left\|
A_t^\star-\bar\mu_t
\right\|_2
}{
\sqrt D
},
\epsilon_\alpha
\right\},
\label{eq:app-analysis-scale}
\end{equation}
and define
\begin{equation}
\varrho_t
=
\alpha_t\sqrt D.
\label{eq:app-proposal-radius}
\end{equation}

For $G=2m$, sample independent directions $\zeta_{t,j}$ uniformly
from the sphere of radius $\sqrt D$.
Include the antithetic direction $-\zeta_{t,j}$ for every sample.
This procedure is equivalent to normalizing isotropic Gaussian
directions to unit per-coordinate root-mean-square magnitude.

The paired candidates and their errors are
\begin{align}
\widetilde Z_{t,0}^{j,+}
&=
\bar\mu_t+\alpha_t\zeta_{t,j},
&
e_t^{j,+}
&=
J_t
\left(
\widetilde Z_{t,0}^{j,+}
\right),
\nonumber\\
\widetilde Z_{t,0}^{j,-}
&=
\bar\mu_t-\alpha_t\zeta_{t,j},
&
e_t^{j,-}
&=
J_t
\left(
\widetilde Z_{t,0}^{j,-}
\right).
\label{eq:app-analysis-pairs}
\end{align}

For the complete candidate group, define the mean error $\bar e_t$,
the group standard deviation $s_{e,t}$, and the activity gate
\begin{equation}
\chi_t
=
\mathbf 1
\left[
s_{e,t}\ge\delta_e
\right].
\end{equation}
The group-relative weights are
\begin{equation}
w_t^i
=
\chi_t
\frac{
\bar e_t-e_t^i
}{
s_{e,t}+\epsilon_w
}.
\label{eq:app-analysis-weights}
\end{equation}
Equivalently, let
$r_t^i=-e_t^i$, $\bar r_t=-\bar e_t$, and
$s_{r,t}=s_{e,t}$. Then
\begin{equation}
w_t^i
=
\chi_t
\frac{
r_t^i-\bar r_t
}{
s_{r,t}+\epsilon_w
}.
\label{eq:app-standardized-score}
\end{equation}
Thus, $w_t^i$ is a gated standardized candidate score within the
current group. For active groups, candidates with terminal errors
below the group mean receive positive weights, candidates above
the group mean receive negative weights, and candidates at the
group mean receive zero weight. For inactive groups, all candidate
weights are zero. Since negation changes the mean but preserves
the standard deviation, the error and score representations define
the same weights.

The stop-gradient surrogate is
\begin{equation}
\mathcal L_{\mathrm{GRO},t}(\mu_t)
=
\frac{1}{
2GD\alpha_t^2
}
\sum_{i=1}^{G}
w_t^i
\left\|
\widetilde Z_{t,0}^{i}
-
\mu_t
\right\|_2^2.
\label{eq:app-analysis-surrogate}
\end{equation}
The candidates, errors, perturbation scale, and weights are held fixed
when this surrogate is differentiated.

\begin{lemma}[Gaussian score representation]
Let
\begin{equation}
\pi_t(z\mid\mu)
=
\mathcal N
\left(
z\mid\mu,
\alpha_t^2I_D
\right).
\label{eq:app-gaussian-location-family}
\end{equation}
The weights satisfy
\begin{equation}
\sum_{i=1}^{G}
w_t^i
=
0.
\label{eq:app-zero-sum-weights}
\end{equation}
Therefore, the GRO surrogate admits the exact representation
\begin{equation}
\mathcal L_{\mathrm{GRO},t}(\mu)
=
-\frac1{GD}
\sum_{i=1}^{G}
w_t^i
\log
\pi_t
\left(
\widetilde Z_{t,0}^{i}
\mid
\mu
\right).
\label{eq:app-gaussian-score-form}
\end{equation}
Consequently,
\begin{equation}
-\nabla_\mu
\mathcal L_{\mathrm{GRO},t}(\mu)
=
\frac1{GD}
\sum_{i=1}^{G}
w_t^i
\nabla_\mu
\log
\pi_t
\left(
\widetilde Z_{t,0}^{i}
\mid
\mu
\right).
\label{eq:app-gaussian-score-gradient}
\end{equation}
At $\mu=\bar\mu_t$, this becomes
\begin{equation}
-\nabla_\mu
\mathcal L_{\mathrm{GRO},t}(\bar\mu_t)
=
\frac1{GD\alpha_t}
\sum_{i=1}^{G}
w_t^i\zeta_{t,i}.
\label{eq:app-gaussian-score-at-mean}
\end{equation}
\end{lemma}

\par\noindent\textit{Proof.}\enspace
Under the stop-gradient treatment of $\alpha_t$, the negative log
density is
\begin{equation}
-\log
\pi_t(z\mid\mu)
=
\frac{
\|z-\mu\|_2^2
}{
2\alpha_t^2
}
+
c_t.
\label{eq:app-gaussian-negative-log-density}
\end{equation}
Here $c_t$ is independent of $z$ and $\mu$ under the
stop-gradient treatment of $\alpha_t$.
Multiplying
Eq.~\eqref{eq:app-gaussian-negative-log-density}
by $w_t^i$, summing over the candidate group, and using
Eq.~\eqref{eq:app-zero-sum-weights}
removes the constant term and gives
Eq.~\eqref{eq:app-gaussian-score-form}.
Differentiating the resulting expression gives
Eq.~\eqref{eq:app-gaussian-score-gradient}.
At $\mu=\bar\mu_t$,
\begin{equation}
\left.
\nabla_\mu
\log
\pi_t
\left(
\widetilde Z_{t,0}^{i}
\mid
\mu
\right)
\right|_{\mu=\bar\mu_t}
=
\frac{
\zeta_{t,i}
}{
\alpha_t
}.
\label{eq:app-score-at-detached-mean}
\end{equation}
Substituting
Eq.~\eqref{eq:app-score-at-detached-mean} into
Eq.~\eqref{eq:app-gaussian-score-gradient} gives
Eq.~\eqref{eq:app-gaussian-score-at-mean}.
\par\medskip

\noindent\textbf{Relation to Group-Relative Scoring and Antithetic Sampling.}
Equation~\eqref{eq:app-gaussian-score-gradient} has the
weighted-score form of the first-order term of an unclipped
group-relative policy update~\cite{shao2024deepseekmath}.
At $\mu=\bar\mu_t$, the $1/G$-averaged weighted score of that
update differs from Eq.~\eqref{eq:app-gaussian-score-at-mean}
only by the fixed factor $1/D$ introduced by the surrogate
normalization.
This correspondence concerns the update structure only, and
Flow-GRO uses a distinct demonstration-relative source-space
objective.

The auxiliary Gaussian family provides an exact score
representation of the surrogate, while the implemented candidates
are paired fixed-radius source proposals. Antithetic sampling and
standardized scores provide the pairwise source direction analyzed
below.

The use of antithetic directions and standardized candidate scores is
also consistent with established variance-reduction and fitness-shaping
constructions in evolution strategies~\cite{salimans2017evolution}.
Unlike parameter-space ES, the perturbations are applied to the per-example source output in the $D$-dimensional action space.
The candidate-completion graph is not differentiated, and the resulting source-space direction is backpropagated through the source branch and its upstream computation.
Candidate quality is measured by demonstration-relative terminal errors rather than environment returns.
The contribution of Flow-GRO lies in the source-space formulation, the
completed-action comparison, and its interaction with finite-step
path-state supervision.

The score representation concerns the surrogate before antithetic
simplification.
In the realized source direction, the group-mean term cancels within
each antithetic group.
The update is then determined by pairwise error differences,
group-scale normalization, and activity gating.

\subsection{Exact Antithetic Source Direction}

\begin{proposition}[Exact antithetic direction]
At $\mu_t=\bar\mu_t$, the surrogate has zero forward value and its
negative gradient is
\begin{equation}
d_t
=
-\frac{
\chi_t
}{
GD\alpha_t
\left(
s_{e,t}+\epsilon_w
\right)
}
\sum_{j=1}^{m}
\left(
e_t^{j,+}-e_t^{j,-}
\right)
\zeta_{t,j}.
\label{eq:app-exact-antithetic}
\end{equation}
\end{proposition}

\par\noindent\textit{Proof.}\enspace
All candidates are equidistant from $\bar\mu_t$, and the weights
satisfy Eq.~\eqref{eq:app-zero-sum-weights}. Hence
\begin{equation}
\mathcal L_{\mathrm{GRO},t}
\left(
\bar\mu_t
\right)
=
0.
\label{eq:app-zero-forward-value}
\end{equation}
Despite its zero forward value, the stop-gradient surrogate retains
the intended backward contribution. Evaluating
Eq.~\eqref{eq:app-gaussian-score-at-mean}
and substituting
Eq.~\eqref{eq:app-analysis-weights}
gives
\begin{equation}
-\nabla_{\mu_t}
\mathcal L_{\mathrm{GRO},t}
=
\frac1{GD\alpha_t}
\sum_{i=1}^{G}
w_t^i\zeta_{t,i}.
\label{eq:app-weighted-direction}
\end{equation}
For each antithetic pair, the group-mean terms cancel.
The two weighted directions then combine into
Eq.~\eqref{eq:app-exact-antithetic}.
\par\medskip

The realized direction is determined by pairwise terminal-error
differences. The group standard deviation controls its magnitude,
and the activity gate determines whether the update is enabled.

\subsection{Finite-Radius Smoothing Interpretation}

Define the raw antithetic direction
\begin{equation}
d_t^{\mathrm{raw}}
=
-\frac1{GD\alpha_t}
\sum_{j=1}^{m}
\left(
e_t^{j,+}-e_t^{j,-}
\right)
\zeta_{t,j},
\label{eq:app-raw-direction-new}
\end{equation}
and define the radius-$\varrho_t$ ball-smoothed terminal objective
\begin{equation}
\widetilde J_{t,\varrho_t}(\mu)
=
\mathbb E_{
v\sim\operatorname{Unif}(\mathbb B^D)
}
\left[
J_t
\left(
\mu+\varrho_t v
\right)
\right].
\label{eq:app-ball-smoothed-objective}
\end{equation}

\begin{proposition}[Expected finite-radius direction]
For $\varrho_t>0$, assume that $J_t$ is locally Lipschitz on a
neighborhood of the closed radius-$\varrho_t$ ball. Then
\begin{equation}
\mathbb E
\left[
d_t^{\mathrm{raw}}
\mid
\bar\mu_t,
\varrho_t
\right]
=
-\frac1D
\nabla
\widetilde J_{t,\varrho_t}
\left(
\bar\mu_t
\right).
\label{eq:app-smoothed-direction}
\end{equation}
The expectation is over the sampled directions, with the training
example, effective action condition, source-to-action map, and
radius $\varrho_t$ held fixed. The gradient is taken with respect
to the ball center at fixed radius, consistently with the
stop-gradient treatment of the proposal scale.
\end{proposition}

\par\noindent\textit{Proof.}\enspace
Let
\begin{equation}
u
=
\frac{
\zeta
}{
\sqrt D
}.
\label{eq:app-unit-sphere-direction}
\end{equation}
By Eq.~\eqref{eq:app-unit-sphere-direction}, $u$ is uniformly
distributed on the unit sphere and
$\varrho_t=\alpha_t\sqrt D$.
Antithetic symmetry gives
\begin{align}
&
\mathbb E_u
\left[
\left(
J_t(\bar\mu_t+\varrho_t u)
-
J_t(\bar\mu_t-\varrho_t u)
\right)u
\right]
\notag\\
&\qquad=
2\mathbb E_u
\left[
J_t(\bar\mu_t+\varrho_t u)u
\right].
\end{align}
The sphere-to-ball identity~\cite{flaxman2004online} gives
\begin{equation}
\nabla
\widetilde J_{t,\varrho_t}
\left(
\bar\mu_t
\right)
=
\frac{D}{\varrho_t}
\mathbb E_u
\left[
J_t(\bar\mu_t+\varrho_t u)u
\right].
\end{equation}
For locally Lipschitz $J_t$, let $J_t^\varepsilon$ be a standard
mollification. Choose a sufficiently small closed neighborhood
$\mathcal U$ of $\bar\mu_t$ such that every translated ball
$\mu+\varrho_t\mathbb B^D$, $\mu\in\mathcal U$, remains inside
a compact subset of the Lipschitz neighborhood. The smooth
sphere-to-ball identity holds for $J_t^\varepsilon$. Since
$J_t^\varepsilon\to J_t$ uniformly on this compact set, the
corresponding ball averages and boundary-gradient expressions
converge uniformly over $\mathcal U$. Hence the limiting ball
average is continuously differentiable on $\mathcal U$ and has
the same boundary representation. Substituting $G=2m$ and
$\varrho_t=\alpha_t\sqrt D$ gives
Eq.~\eqref{eq:app-smoothed-direction}.
\par\medskip

The implemented update satisfies
\begin{equation}
d_t
=
\frac{
\chi_t
}{
s_{e,t}+\epsilon_w
}
d_t^{\mathrm{raw}}.
\label{eq:app-full-normalized-direction}
\end{equation}
Equation~\eqref{eq:app-smoothed-direction} characterizes the
expected raw direction as the negative gradient of the
ball-smoothed terminal objective, up to the factor $1/D$.
For an active group,
Eq.~\eqref{eq:app-full-normalized-direction} applies a positive,
error-dependent scale and therefore preserves every nonzero
realized comparison direction. Since this scale varies across
candidate draws, we analyze the expectation of the normalized
update separately.
Corollary~\ref{cor:app-affine-implemented-mean} shows that, under
an affine terminal objective, the expected implemented update is
a nonnegative multiple of the negative terminal-objective
gradient, with strict alignment whenever the activity gate
activates with positive probability.

\subsection{Normalization, Alignment, and Variance}
\label{app:gro-normalization}

For the following normalization and variance results, assume that $J_t$ is affine on the entire candidate ball, with $g_t=\nabla J_t(\bar\mu_t)$:
\begin{equation}
J_t(\bar\mu_t+h)
=
J_t(\bar\mu_t)
+
g_t^\top h.
\label{eq:app-affine-objective}
\end{equation}
Define
\begin{equation}
\mathsf M_t
=
\frac1m
\sum_{j=1}^{m}
\zeta_{t,j}
\zeta_{t,j}^\top.
\label{eq:app-direction-matrix-new}
\end{equation}
Then
\begin{equation}
s_{e,t}^2
=
\alpha_t^2
g_t^\top
\mathsf M_t
g_t,
\qquad
d_t^{\mathrm{raw}}
=
-\frac1D
\mathsf M_tg_t,
\label{eq:app-affine-normalization-new}
\end{equation}
and
\begin{equation}
d_t
=
-\frac{
\chi_t\mathsf M_tg_t
}{
D
\left(
\alpha_t
\sqrt{
g_t^\top
\mathsf M_t
g_t
}
+
\epsilon_w
\right)
}.
\label{eq:app-affine-full-direction}
\end{equation}

\begin{corollary}[Affine expected direction]
\label{cor:app-affine-implemented-mean}
Under Eq.~\eqref{eq:app-affine-objective}, let $g_t\ne0$ and sample
independent uniform spherical directions as in the method.
With the example, action condition, map, center, and radius fixed,
$\mathbb E_{\zeta}[d_t]=-c_t^{\mathrm{aff}}g_t/\|g_t\|_2$
for some $c_t^{\mathrm{aff}}\ge0$.
The coefficient is positive whenever $\Pr_{\zeta}(\chi_t=1)>0$.
\end{corollary}

\par\noindent\textit{Proof.}\enspace
For any orthogonal $R$ satisfying $Rg_t=g_t$, replacing every
$\zeta_{t,j}$ by $R\zeta_{t,j}$ preserves their joint law, the group
standard deviation, and the activity gate. It maps
$\mathsf M_t$ to $R\mathsf M_tR^\top$ and $d_t$ to $Rd_t$ by
Eq.~\eqref{eq:app-affine-full-direction}.
Thus $\mathbb E_{\zeta}[d_t]$ is fixed by every such $R$ and lies
in $\operatorname{span}(g_t)$.
Equation~\eqref{eq:app-affine-full-direction} gives $g_t^\top d_t\le0$,
with strict inequality almost surely on active groups, fixing the
sign and the stated positivity condition.
\par\medskip

The stabilizer $\epsilon_w$ controls normalization when the
group-error scale is small, while the threshold $\delta_e$
deactivates low-variation groups.

\noindent\textbf{Orthogonal Direction Special Case.}
Under Eq.~\eqref{eq:app-affine-objective}, suppose the $m$ sampled
directions are mutually orthogonal, and let $P_t$ denote the
orthogonal projector onto their span. If
$P_tg_t\neq0$, $\chi_t=1$, and $\epsilon_w=0$, then
\begin{equation}
d_t
=
-\frac{1}{\alpha_t\sqrt{mD}}
\frac{P_tg_t}{\|P_tg_t\|_2}.
\label{eq:app-scale-free-step}
\end{equation}
Under the mutually orthogonal assumption,
Eq.~\eqref{eq:app-scale-free-step} holds exactly. The implemented
sampler uses independent spherical directions, whose normalized
pairwise inner products concentrate near zero when $m\ll D$.
The equation therefore provides a useful high-dimensional
interpretation of the implemented update. In this special case,
group normalization removes the magnitude of the projected affine
gradient while preserving its descent direction. The proposal
scale $\alpha_t$ sets the source-space step scale, while
$\lambda_{\mathrm{GRO}}$ controls the contribution of this
comparison direction to the joint training update.

For independent spherical directions,
\begin{equation}
\mathbb E
\left[
d_t^{\mathrm{raw}}
\right]
=
-\frac1Dg_t,
\mathbb E
\left[
\left\|
d_t^{\mathrm{raw}}
-
\mathbb E
\left[
d_t^{\mathrm{raw}}
\right]
\right\|_2^2
\right]
=
\frac{
D-1
}{
mD^2
}
\|g_t\|_2^2.
\label{eq:app-raw-variance}
\end{equation}
For $\zeta$ uniform on the sphere of radius $\sqrt D$, $\mathbb E[\zeta\zeta^\top]=I_D$ and $\mathbb E\|\zeta\zeta^\top g_t\|_2^2
=D\|g_t\|_2^2$. Applying these identities to Eq.~\eqref{eq:app-affine-normalization-new} and using independence across the $m$ directions yields Eq.~\eqref{eq:app-raw-variance}.
For fixed $D$ and $g_t$,
Eq.~\eqref{eq:app-raw-variance} shows that the variance decreases
proportionally to $1/m$ with the number of antithetic pairs.

\begin{figure}[!t]
    \centering
    \includegraphics[width=0.62\linewidth]{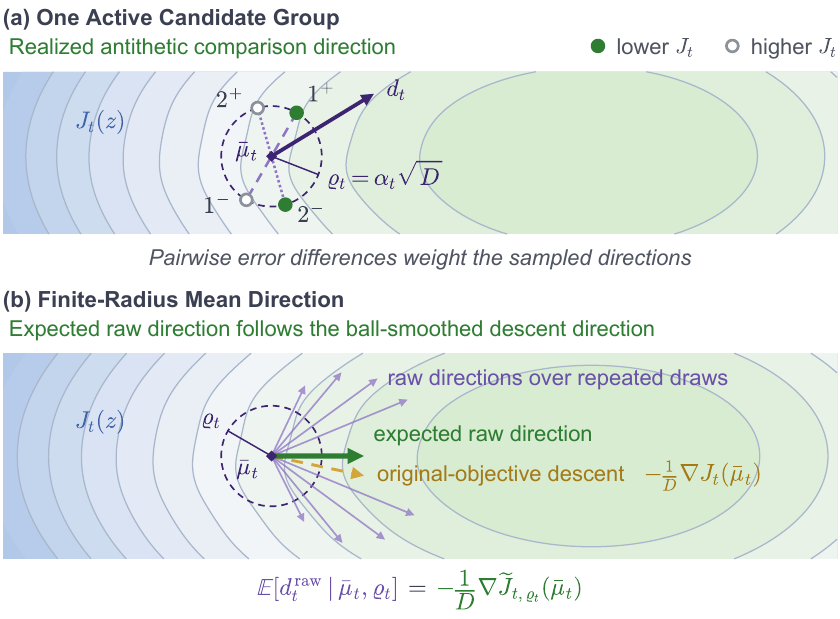}
    \caption{
    \textbf{Source-space interpretation of GRO.}
    Panel (a) shows the realized update from one active antithetic
    candidate group, where pairwise terminal-error differences weight
    the sampled directions.
    Panel (b) shows raw directions over repeated group draws.
    Their conditional mean follows the negative gradient of the
    radius-$\varrho_t$ ball-smoothed terminal objective up to the factor
    $1/D$.
    The green arrow shows the finite-radius mean direction, while the
    dashed orange arrow shows the scaled descent direction of the
    original terminal objective at $\bar\mu_t$.
    The implemented GRO update additionally applies activity gating
    and group normalization.
    }
    \label{fig:app-gro-direction-geometry}
\end{figure}

\noindent\textbf{Relation to the Original Terminal Objective.}
For a general, possibly non-affine $J_t$, suppose that $\nabla J_t$ is $L_t$-Lipschitz on the radius-$\varrho_t$ ball. Then
\begin{equation}
\left\|
\nabla
\widetilde J_{t,\varrho_t}
\left(
\bar\mu_t
\right)
-
\nabla
J_t
\left(
\bar\mu_t
\right)
\right\|_2
\le
L_t\varrho_t
\frac{D}{D+1}.
\label{eq:app-smoothing-bias}
\end{equation}
Differentiate the ball average under the expectation, apply the
Lipschitz bound, and use
$\mathbb E\|v\|_2=D/(D+1)$ for
$v\sim\operatorname{Unif}(\mathbb B^D)$ to obtain this bound.
Let
\[
g_t=\nabla J_t(\bar\mu_t),
\qquad
\widetilde g_t
=
\nabla\widetilde J_{t,\varrho_t}(\bar\mu_t).
\]
By Cauchy--Schwarz,
\[
\left\langle
g_t,
\widetilde g_t
\right\rangle
\ge
\|g_t\|_2
\left(
\|g_t\|_2
-
\|\widetilde g_t-g_t\|_2
\right).
\]
Since Eq.~\eqref{eq:app-smoothed-direction} gives
$\mathbb E[d_t^{\mathrm{raw}}]
=-\widetilde g_t/D$, the expected raw direction is a strict
descent direction for the original terminal objective whenever
\begin{equation}
\left\|
\nabla
J_t
\left(
\bar\mu_t
\right)
\right\|_2
>
L_t\varrho_t
\frac{D}{D+1}.
\end{equation}
In the affine case, ball smoothing leaves the gradient unchanged, and
\begin{equation}
\mathbb E
\left[
d_t^{\mathrm{raw}}
\right]
=
-\frac1D
\nabla
J_t
\left(
\bar\mu_t
\right).
\end{equation}

These results characterize the GRO direction in source-output
coordinates for a fixed training example, effective action
condition, and source-to-action map.

\end{document}